\documentclass{article}

\usepackage{microtype}
\usepackage{graphicx}
\usepackage{booktabs}
\usepackage{hyperref}

\usepackage[preprint]{icml2027}
\usepackage{etoolbox}
\hypersetup{pdfsubject={}}
\makeatletter
\renewcommand{\ICML@preprint}{\textit{Preprint.}}
\patchcmd{\printAffiliationsAndNotice}{{\bf AUTHORERR: Missing \textbackslash{}icmlcorrespondingauthor.}}{}{}{\PackageError{main}{printAffiliationsAndNotice not patched}{}}
\makeatother

\usepackage{amsmath}
\usepackage{amssymb}
\usepackage{mathtools}
\usepackage{amsthm}
\usepackage{nicefrac}
\usepackage{enumitem}
\usepackage[capitalize,noabbrev]{cleveref}

\theoremstyle{plain}
\newtheorem{proposition}{Proposition}[section]

\newcommand{\E}{\mathbb{E}}

\newcommand{\ctx}{\mathcal{D}}

\icmltitlerunning{What Physics Do Embodied In-Context Learners Infer from Demonstrations?}

\begin{document}

\twocolumn[
  \icmltitle{What Physics Do Embodied In-Context Learners Infer from Demonstrations?}

  \begin{icmlauthorlist}
    \icmlauthor{Kaizhen Tan}{nyu}
    \icmlauthor{Xin Xu}{cmu}
    \icmlauthor{Siru Tao}{cmu}
    \icmlauthor{Hanzhe Hong}{cmu}
    \icmlauthor{Yang Feng}{columbia}
    \icmlauthor{Heqing Du}{columbia}
  \end{icmlauthorlist}
  \icmlaffiliation{nyu}{New York University}
  \icmlaffiliation{cmu}{Carnegie Mellon University}
  \icmlaffiliation{columbia}{Columbia University}
  \icmlkeywords{In-context learning, imitation learning, robot learning, physical reasoning}
  \vskip 0.34in
  \begin{center}
\captionsetup{hypcap=false}
\includegraphics[width=\textwidth]{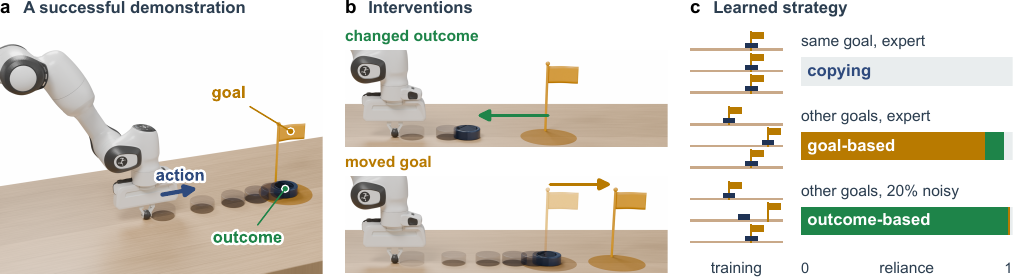}
\captionof{figure}{\textbf{Three strategies for using a demonstration.} (a) A demonstration contains an action, its intended goal, and its observed outcome. If the action succeeds, the puck stops at the goal, and either distance reveals the hidden friction once the action is known. The arm that holds the simulated pusher is drawn for illustration. (b) We change the outcome by replaying the action under a different friction coefficient, and we move the goal by assigning a different goal to the same trajectory. (c) Strategies learned from different training demonstrations. The bars show the reliance of the robot policies of \cref{sec:vla} on goals (amber) and on outcomes (green). Flags mark goals and pucks mark outcomes.}
\label{fig:teaser}
\end{center}

  \vskip 0.2in
]

\printAffiliationsAndNotice{}

\begin{abstract}
A robot that observes a successful demonstration can copy the demonstrated action or infer the physical properties of the scene. Even if the robot succeeds at a new goal, its success does not reveal whether it relied on the demonstrator's intended goal or on the observed outcome. We distinguish these strategies by independently varying the goals and the outcomes of physically valid demonstrations. In a controlled sliding task and in simulated robot manipulation, the strategy that a policy learns depends strongly on its training demonstrations. Policies trained on successful demonstrations of the same goal copy the demonstrated action. Policies trained on successful demonstrations of other goals generalize, but often rely on the intended goal and are misled when a demonstration misses it. Including imperfect demonstrations in 20\% of the training contexts leads pretrained robot policies to use the observed outcomes. Their success with a single noisy demonstration then rises from 40\% to 99\%, and they correct most of their own failures. We further change the law of motion of familiar objects, for example by damping a puck that was slowed by friction during training. The policies then adjust their speed in the correct direction, but even after two failures at different speeds, the size of the adjustment remains consistent with the original law. They thus adapt to unknown physical parameters but continue to apply the law of motion associated with a familiar object.

\end{abstract}

\section{Introduction}
\label{sec:intro}

A robot watches a person slide a puck across a table to a mark. The robot could simply repeat the push. Alternatively, it could estimate the friction of the table from the strength of the push, using either the distance to the mark or the distance that the puck actually traveled. Because the puck stopped at the mark, all three strategies prescribe the same action. Now suppose that the puck slides past the mark. A robot that relies on the intended goal overestimates the friction and pushes too hard, whereas a robot that relies on the observed stopping distance can correct the push.

Robot policies that learn in context use demonstrations to select actions without updating their parameters~\citep{fu2025icrt,sridhar2025ricl,vosylius2025instant}. We investigate what information such policies extract from demonstrations and how their training influences it. To infer physics, a policy may estimate an unknown parameter, such as the friction coefficient, under a familiar law of motion, or infer which law governs the observed motion.

Success on the demonstrated task does not reveal what a policy has inferred. When a demonstration reaches its goal, copying, goal-based inference, and outcome-based inference prescribe the same action for that goal and achieve the same training loss. A new goal distinguishes copying from inference, and a demonstration that misses its goal distinguishes goal-based from outcome-based inference.

We therefore construct demonstrations in which the intended goal and the observed outcome provide conflicting evidence about the physical parameters (\cref{fig:teaser}). To change the outcome, we replay the recorded action in simulation under a different friction coefficient. To move the goal, we assign a different goal to the same trajectory. The response of the policy's next action to each change quantifies its reliance on outcomes and on goals. We study transformers in a sliding task with a closed-form solution, robot policies fine-tuned from vision-language models on manipulation tasks, and language models that receive demonstrations as text.

The strategy of a policy depends strongly on its training demonstrations. Policies trained on successful demonstrations of the same goal copy the demonstrated action, although every context contains enough information to infer the physics. Policies trained on successful demonstrations of other goals generalize to new goals. In the sliding task, a minimum-norm analysis of behavior cloning predicts how much they rely on goals and on outcomes. In the manipulation tasks, they rely mainly on goals.

Including noisy demonstrations, which miss their goals, in 20\% of the training contexts leads the manipulation policies to rely on outcomes instead. Given expert demonstrations, both kinds of policies achieve 100\% success on new goals. With a single noisy demonstration, however, success falls to 40\% for policies that rely on goals, compared with 99\% for policies that rely on outcomes. Policies that rely on outcomes also correct most of their own failures.

The ability to correct failures raises a further question. Do the policies identify the law of motion, or do they estimate the parameters of a law that they associate with a familiar object? To distinguish the two, we change the dynamics of familiar objects but not their appearance or the instructions. A puck that was slowed by friction in training is now damped, and a cart that was damped is now slowed by friction. The policies encountered both laws in training, each with a different object. Even after two failures at different speeds, they adjust their speed in the correct direction but by the amount that the original law requires. They adapt to unknown parameters but continue to apply the familiar law.

We introduce physically valid interventions that separately measure how strongly a policy relies on goals and on outcomes (\cref{sec:interventions}), and we characterize when behavior cloning favors each strategy in a controlled setting (\cref{sec:theory}). Across 105 robot policies and 20 language models, we examine how these strategies affect generalization and the recovery from failures (\cref{sec:slide,sec:vla,sec:llm}). For the robot policies, we also test whether the corrections adapt to a change of the law of motion (\cref{sec:laws}).

\section{How Policies Use Demonstrations}
\label{sec:setup}

\subsection{Demonstration-Conditioned Policies}
\label{sec:policies}

Each task specifies an initial state, a goal $g$, and a law of motion with hidden parameters $\theta$, such as the friction coefficient between an object and the table. A demonstration contains the intended goal of the demonstrator, the executed actions, and the resulting states, which we call the outcome. A demonstration-conditioned policy $\pi(a\mid s,g,\ctx)$ receives a context $\ctx$ of demonstrations and the task to be solved, called the query, which has the same hidden parameters. We train the policy by behavior cloning to predict the actions of an expert that knows $\theta$.

We construct four kinds of training contexts by varying two properties of the demonstrations. First, they have either the \emph{same goal} as the query or \emph{other goals}. We define goals as the same if their target distances are equal, although starting positions and directions always differ. Second, they are executed either by the \emph{expert}, so that every outcome coincides with its goal, or with \emph{noise} added to the action, so that the outcomes deviate from the goals.

\subsection{Three Strategies}
\label{sec:uses}

If a demonstration has the same goal as the query, the policy can \emph{copy} the demonstrated action. It then reuses the impulse or the release speed and only adapts the direction to the query. If the goals differ, the policy has to adjust the action to the hidden parameters, and a demonstration provides two sources of evidence for this adjustment. \emph{Outcome-based inference} estimates the parameters from the demonstrated action and the resulting motion. \emph{Goal-based inference} estimates them from the demonstrated action and the intended goal, assuming that the demonstrator chose an appropriate action. Outcomes remain informative even if the execution was imperfect or if the policy itself acted.

\subsection{Measuring Reliance on Goals and Outcomes}
\label{sec:interventions}

To distinguish these strategies, we modify one part of a demonstration and leave the rest as recorded. We change the \emph{outcomes} by executing the recorded actions again under different parameters $\theta'$ and recording the resulting motion. We move the \emph{goals} by assigning different goals to the recorded trajectories, as if the demonstrator had aimed elsewhere and missed. Both interventions produce demonstrations that are physically possible. We apply them to expert demonstrations with the same goal as the query, for which the three strategies prescribe the same action, and compare the action of the policy before and after the intervention.

For each intervention, we define a reference that uses only the modified evidence. If the outcomes change, the reference is the expert for $\theta'$. If the goals move, it is an expert that infers $\theta$ from the new goals. Let $\Delta a_n$ denote the change in the policy's action in episode $n$ and $\Delta a^{\mathrm{ref}}_n$ the change in the action of the reference. We regress $\Delta a_n$ on $\Delta a^{\mathrm{ref}}_n$ with the intercept fixed at zero and call the coefficient
\begin{equation}
\beta=\frac{\sum_n \Delta a_n\,\Delta a^{\mathrm{ref}}_n}{\sum_n \bigl(\Delta a^{\mathrm{ref}}_n\bigr)^2}
\label{eq:reliance}
\end{equation}
the \emph{reliance} of the policy on outcomes or on goals, depending on which of them we modified. A reliance of one means that the policy responds on average as strongly as the reference, zero means that it shows no systematic response, and a negative value means that it responds in the opposite direction. Values above one indicate a stronger response than that of the reference. Actions enter \cref{eq:reliance} as the logarithm of the impulse in the sliding task and of the release speed in all other tasks.

\begin{table}[t]
\caption{\textbf{Predictions for copying, goal-based inference, and outcome-based inference.} Reliance on outcomes and on goals, and performance on new goals, with noisy demonstrations, and after the policy's own failures.}
\label{tab:predictions}
\centering
\small
\setlength{\tabcolsep}{3.2pt}
\begin{tabular}{@{}lccccc@{}}
\toprule
 & \multicolumn{2}{c}{reliance on} & new & noisy & own \\
\cmidrule(lr){2-3}
strategy & outcomes & goals & goals & demos & failures \\
\midrule
copying & 0 & 0 & fails & fails & repeats \\
goal-based & 0 & 1 & solves & fails & repeats \\
outcome-based & 1 & 0 & solves & solves & corrects \\
\bottomrule
\end{tabular}
\end{table}

The two coefficients predict how a policy responds to new goals and to imperfect demonstrations (\cref{tab:predictions}). Suppose that we change the outcomes of a successful context and also move its goals to the new outcomes. The result is another successful context, recorded under $\theta'$ for a different goal. A policy that solves new goals must respond fully to this joint change, so its two reliances sum to one if the effects of the two interventions are additive. Success on new goals therefore constrains the sum of the coefficients, but provides little information about either coefficient individually.

Demonstrations that miss their goals reveal the difference, because only their outcomes are consistent with the physics. A failed attempt of the policy itself provides a similar test. The policy chose this action for the goal of the query, so goal-based inference reproduces its original estimate of the parameters, and the policy repeats the action. The observed outcome provides new evidence, and outcome-based inference corrects the estimate.

\subsection{Predictions for Behavior Cloning}
\label{sec:theory}

Behavior cloning constrains a policy only on the support of its training distribution. The sliding task of \cref{sec:slide} admits an exact characterization of these constraints. A puck launched with impulse $J$ stops after a distance $d=\kappa J^2$, where $\kappa$ combines friction and mass. Consider a query at distance $d_q$ and a demonstration $i$ with log impulse $\ell_i$ and stopping distance $d_i$, and let $x_i=\log d_i-\log d_q$ denote the deviation of its outcome from the goal of the query. The expert's log impulse for the query is then $\ell_i-x_i/2$, which outcome-based inference recovers. Copying predicts $\ell_i$.

\begin{proposition}
\label{prop:identify}
Let the demonstrations aim at the distance of the query, without recording their goals, and be executed with log impulses that deviate from the expert's by $\varepsilon_i\sim\mathcal{U}[-a,a]$. A predictor of the log impulse attains the minimum squared loss if and only if it equals $\ell_i-x_i/2$ on almost every training context, where $|x_i|\le 2a$. For $a=0$, copying, $\ell_i$, and correcting, $\ell_i-x_i/2$, both attain the minimum. For $a>0$, every minimizer corrects deviations up to $2a$, and its response beyond this range is not constrained.
\end{proposition}

With successful demonstrations of the same goal, copying and correcting therefore achieve the same training loss. Execution noise distinguishes the two and constrains the correction within the range of the deviations that occur in training. If goals are not recorded, a query at $r$ times the demonstrated distance is also a deviation, $x_i=-\log r$, so the noise level in training determines for which new goals the action is constrained.

\begin{figure*}[t]
\centering
\includegraphics[width=\textwidth]{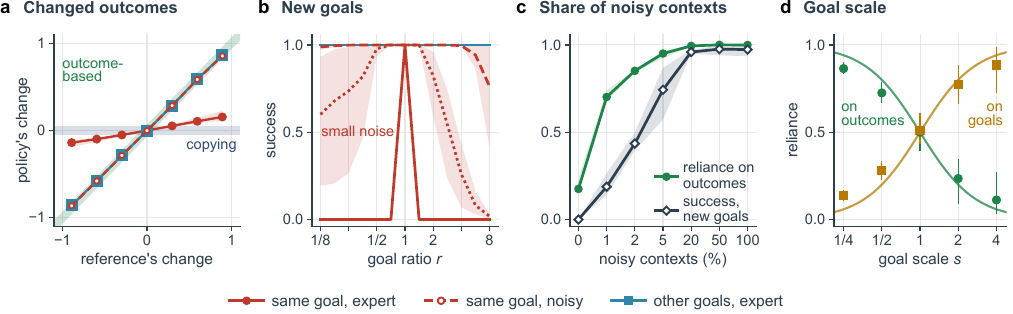}
\caption{\textbf{Effects of the training demonstrations in the sliding task.} (a) Change of the policy's log impulse after the outcomes change, against the change of the reference, here the expert. (b) Success at $r$ times the demonstrated distance. Dotted line: noise $a=0.1$ instead of $0.5$ in training. (c) Reliance on outcomes and mean success on new goals ($r\neq1$) for the same goal with a share of noisy contexts. (d) Measured (markers) and predicted (lines) reliance for expert demonstrations of other goals, with recorded goals scaled by $s$.}
\label{fig:slide}
\end{figure*}

When several predictors minimize the training loss, the optimization algorithm determines which of them is learned. We consider a predictor that is linear in the logarithms of the impulse, the outcome distance, the recorded goal distance, and the goal distance of the query, where the first three are averaged over the demonstrations. Gradient descent from zero initialization converges to the minimum-norm predictor among those that minimize the loss~\citep{gunasekar2018characterizing,hastie2022surprises}, which determines the reliances.

\begin{proposition}
\label{prop:minnorm}
Let the recorded goal enter the linear predictor at scale $s$ relative to the other inputs, and let $\rho=s^2/(1+s^2)$. The reliances on outcomes and on goals converge to
\[
\begin{array}{@{}r@{\ }l@{\quad\;}r@{\ }l@{}}
(0,0) & \text{same goal, expert} & (1-\rho,\rho) & \text{other goals, expert}\\[2pt]
(1,-\rho) & \text{same goal, noisy} & (1,0) & \text{other goals, noisy.}
\end{array}
\]
\end{proposition}

The minimum-norm predictor copies whenever copying minimizes the loss. If goals and outcomes are equally informative, it weights them in proportion to their squared scales in the input. \Cref{app:proofs} contains the proofs and analyzes predictors that weight each demonstration separately or are also trained without demonstrations.

\section{A Controlled Sliding Task}
\label{sec:slide}

\begin{figure*}[t]
\centering
\includegraphics[width=\textwidth]{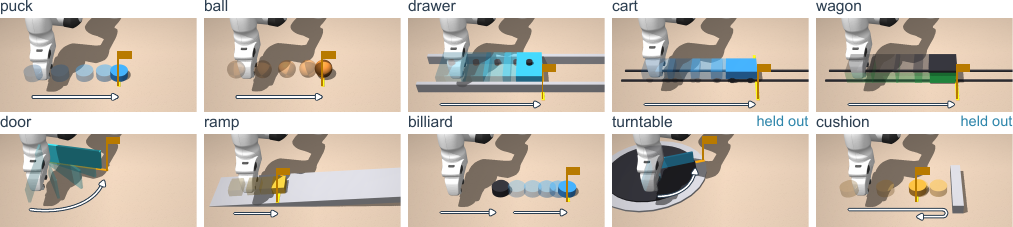}
\caption{\textbf{Ten manipulation tasks with hidden physics.} The robot strikes an object that should come to rest at the goal. Flags mark the goals in this illustration, whereas the policies see them as colored lines. Faint copies and arrows show the motion. The tasks differ in the mechanism and in the hidden property, such as the friction of the puck, the mass of the wagon, or the damping of the door.}
\label{fig:tasks}
\end{figure*}

\paragraph{Task and policies.}
To test the predictions of \cref{sec:theory}, we consider a puck at rest that receives a horizontal impulse $J$ and slides until friction stops it after a distance $d=\kappa J^2$ with $\kappa=1/(2\mu g m^2)$. The friction coefficient $\mu$ and the mass $m$ are hidden, and $\kappa$ varies by two orders of magnitude between episodes. A demonstration specifies the start point, the impulse, and the stopping point of one launch, from which $\kappa$ can be computed. Given the start point and the goal of a query, the policy outputs an impulse. A launch succeeds if the distance between the puck and the goal is less than 10\% of the target distance. The policy is a transformer with 0.85 million parameters that receives up to eight demonstrations. In noisy demonstrations, the log impulse is shifted by up to $a=0.5$ in either direction. For all trained policies in this paper, we report means over three training runs, and plots show the range over runs (\cref{app:slide}).

\paragraph{Successful demonstrations of the same goal.}
Transformers trained on expert demonstrations of the same goal solve every query at the demonstrated distance but fail at all other tested distances, including goals only 40\% farther away (\cref{fig:slide}b). When we change only the outcomes of the demonstrations, the predicted impulse changes very little (\cref{fig:slide}a). If we instead replace the demonstrations with expert demonstrations under a different friction coefficient, the predicted impulse changes by the same amount as the expert's, which confirms that the policies use their context. They therefore mainly copy the demonstrated action, as \cref{prop:minnorm} predicts, although every context contains enough information to infer the physics.

\paragraph{Noisy demonstrations.}
As \cref{prop:identify} predicts, transformers trained on noisy demonstrations of the same goal respond to changed outcomes like the expert (\cref{fig:slide}a), and the range of new goals that they solve increases with the noise level (\cref{fig:slide}b). Replacing 1\% of the expert contexts with noisy contexts increases the reliance on outcomes from 0.18 to 0.70, and with 20\% it approaches one (\cref{fig:slide}c).

\begin{table}[t]
\caption{\textbf{Predicted and measured reliance} of sliding policies whose demonstrations record their goals, with predictions from \cref{prop:minnorm}. $^\dagger$With eight separately weighted demonstrations, the prediction is $-0.89$.}
\label{tab:slide_goal}
\centering
\small
\setlength{\tabcolsep}{5pt}
\begin{tabular}{@{}lrrrr@{}}
\toprule
 & \multicolumn{2}{c}{on outcomes} & \multicolumn{2}{c}{on goals} \\
\cmidrule(lr){2-3}\cmidrule(l){4-5}
training contexts & pred. & meas. & pred. & meas. \\
\midrule
same goal, expert & $0$ & $0.10$ & $0$ & $0.13$ \\
same goal, noisy & $1$ & $1.00$ & $-0.5^\dagger$ & $-0.74$ \\
other goals, expert & $0.5$ & $0.50$ & $0.5$ & $0.51$ \\
other goals, noisy & $1$ & $1.00$ & $0$ & $0.00$ \\
\bottomrule
\end{tabular}
\end{table}

\paragraph{Demonstrations with recorded goals.}
In practice, a demonstration often shows its goal as well. We therefore add the goal to every demonstration and measure both reliances (\cref{tab:slide_goal}). In expert demonstrations of other goals, goals and outcomes are equally informative, and the transformer assigns similar weight to both, as predicted for features of equal scale. When we multiply the goal features by a factor $s$, the policy relies more on goals and less on outcomes, close to the predicted curves (\cref{fig:slide}d). All of these policies solve every new goal, and their two reliances sum to one within 0.01. With noisy demonstrations, however, their success decreases from 1.00 to 0.25 as the reliance on goals increases (\cref{app:slide}).

In noisy demonstrations of other goals, only the outcomes are informative, and transformers trained on them rely exclusively on outcomes. Transformers trained on noisy demonstrations of the same goal correct the demonstrated action by the deviation of the outcome from the recorded goal and fail on new goals. Their reliance on goals is negative, as predicted, but varies less with $s$ than expected (\cref{tab:minnorm_all}).

\section{Pretrained Robot Policies}
\label{sec:vla}

Robot policies are now commonly fine-tuned from vision-language models that were pretrained on web or robot data~\citep{kim2024openvla,black2025pi0}. These models may already encode information about the motion of objects. We examine whether such pretraining changes how a policy uses demonstrations.

\subsection{Tasks and Policies}

\begin{figure*}[t]
\centering
\includegraphics[width=\textwidth]{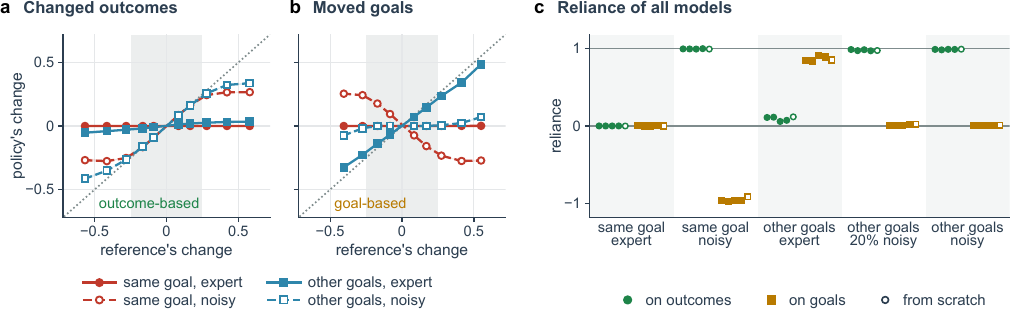}
\caption{\textbf{Responses of pretrained policies to changed outcomes and moved goals.} (a) Change of the log release speed of Qwen3-VL 4B after the outcomes change, against the change of the reference, the expert. The shaded band marks the noise range in training. (b) Change after the goals move, against the change of the goal-based reference. (c) Reliance by training contexts, from left to right for Qwen3-VL 2B, 4B, and 8B, Xiaomi-Robotics-0, and the network trained from scratch.}
\label{fig:vla}
\end{figure*}

We simulate ten tasks in which a Franka arm strikes an object that then moves freely and should stop at a marked goal (\cref{fig:tasks}). The distance that the object covers depends on its release speed and on one hidden property. A demonstration consists of an image of the initial scene, the executed action chunk, and an image of the outcome, and both images show the goal as a colored line. The policy receives an instruction, up to four demonstrations, and the image of the query, and predicts an action chunk. We generate 1.92 million demonstrations of eight training tasks and hold out the turntable and the cushion for testing.

We fine-tune Qwen3-VL~\citep{bai2025qwen3vl} with two, four, and eight billion parameters and the vision-language model of Xiaomi-Robotics-0~\citep{cai2026xiaomi}, which was further trained on robot data. For comparison, we train a smaller network with the same architecture from scratch. We use the four kinds of training contexts of \cref{sec:policies} and a fifth kind with demonstrations of other goals, in which 20\% of the contexts are noisy (\cref{app:strike}). \Cref{app:push} extends the analysis to closed-loop pushing, where the effect of noisy contexts depends on how clearly the outcomes are observed.

\subsection{Effects of Training Demonstrations}
\label{sec:vla_uses}

With expert demonstrations of the same goal in training, policies copy the demonstrated release speed. Neither changed outcomes nor moved goals affect their predictions (\cref{fig:vla}). With noisy demonstrations of the same goal, policies respond to changed outcomes like the expert within the range of the training noise. Beyond this range, where \cref{prop:identify} does not constrain the response, it saturates. We therefore compute the reliance of all robot policies from changes within this range. As in the sliding task, moving the goals changes the speed of these policies in the direction opposite to that of the reference.

Policies trained on expert demonstrations of other goals respond strongly to moved goals and weakly to changed outcomes, so they rely mainly on goals. Noise in 20\% of the training contexts reverses this pattern. The reliance on outcomes is then at least 0.97 for all five models, and the reliance on goals is at most 0.03 (\cref{tab:strike}). For all policies that solve new goals, the sum of the two reliances lies between 0.91 and 1.01.

The pretrained models and the smaller network trained from scratch learn similar strategies from the same training contexts. Their reliances differ by less than 0.1, regardless of the number of parameters and of whether the pretraining included robot data (\cref{fig:vla}c).

\subsection{Effects of Goal Visibility and Demonstration Noise}
\label{sec:vla_evidence}

\begin{figure}[t]
\centering
\includegraphics[width=\columnwidth]{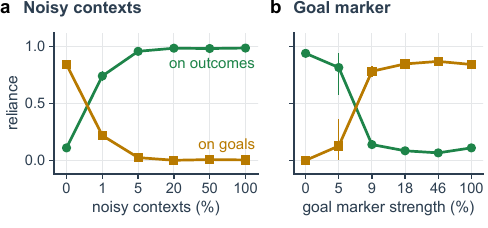}
\caption{\textbf{Demonstration noise and goal visibility influence which evidence a policy uses.} Reliance of policies with two billion parameters trained on demonstrations of other goals, (a) as a function of the share of noisy contexts, and (b) for expert demonstrations with a weakened goal marker. The strength of a marker is the norm of its contribution to the image relative to that of the normal marker.}
\label{fig:evidence}
\end{figure}

\Cref{prop:minnorm} relates the reliances to the scale of the goal in the input. To vary this scale in images, we train policies on expert demonstrations of other goals and gradually weaken the goal marker in the demonstrations, while the goal of the query remains clearly visible. As the marker becomes less visible, policies rely increasingly on the observed outcomes, with the largest change between 9\% and 5\% of the normal marker strength (\cref{fig:evidence}b). Without a marker, they rely on outcomes alone. Execution noise causes a similar shift. If 1\% of the training contexts are noisy, the reliance on outcomes increases from 0.11 to 0.74 (\cref{fig:evidence}a).

\subsection{Imperfect Demonstrations and Failed Attempts}
\label{sec:vla_imperfect}

\begin{table}[t]
\caption{\textbf{Success of the pretrained policies} with expert demonstrations of the same goal, on new goals, with a single noisy demonstration, and at the second attempt with the first one as context. Means over the four pretrained models and all episodes.}
\label{tab:vla_success}
\centering
\small
\setlength{\tabcolsep}{2.5pt}
\begin{tabular}{@{}lcccc@{}}
\toprule
training contexts & same goal & new goal & noisy & 2nd attempt \\
\midrule
same goal, expert & $1.00$ & $0.00$ & $0.35$ & $0.32$ \\
same goal, noisy & $1.00$ & $0.00$ & $0.99$ & $0.96$ \\
other goals, expert & $1.00$ & $1.00$ & $0.40$ & $0.36$ \\
other goals, 20\% noisy & $1.00$ & $1.00$ & $0.99$ & $0.98$ \\
other goals, noisy & $1.00$ & $1.00$ & $0.99$ & $0.99$ \\
\bottomrule
\end{tabular}
\end{table}

With expert demonstrations, policies that rely on goals and policies that rely on outcomes both achieve 100\% success on new goals (\cref{tab:vla_success}). With a single noisy demonstration, policies trained only on expert demonstrations of other goals succeed in 40\% of the episodes, compared with 99\% for policies trained with 20\% noisy contexts.

\begin{figure*}[t]
\centering
\includegraphics[width=\textwidth]{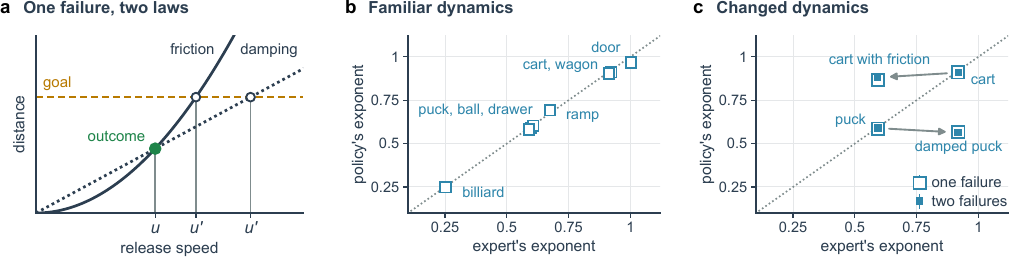}
\caption{\textbf{Corrections hardly change when familiar objects follow a different law of motion.} (a) The speed $u'$ that corrects a failed attempt with speed $u$ depends on the law of motion. (b) Exponent $p$ of the first correction (\cref{eq:correction}) for policies that rely on outcomes, against the exponent of the expert, on the eight training mechanisms. Policies on the diagonal match the expert. (c) Exponents after one failure and after two at different speeds. From the original to the changed dynamics (arrows), the exponent of the expert changes (horizontal), but that of the policies hardly does (vertical).}
\label{fig:corrections}
\end{figure*}

We also test whether policies learn from their own failures. Each policy first acts without demonstrations and then receives its previous attempts as context. All policies solve about a third of the tasks at the first attempt, and policies that copy then repeat their action. Of the failed tasks, policies that rely on goals solve only 6\% at the second attempt, whereas policies that rely on outcomes solve 95 to 98\%.

\section{Do Policies Infer the Law of Motion?}
\label{sec:laws}

Consider a puck that covers only half of the distance to the goal. Under constant friction, the distance is proportional to the square of the release speed, so the robot should increase the speed by a factor of $\sqrt{2}$. Under linear damping, the distance is proportional to the speed, so the robot should double it (\cref{fig:corrections}a). We use this difference to test whether policies that rely on outcomes infer the law from the observed motion or apply the law associated with the object.

\paragraph{Correction exponent.}
If an attempt with release speed $u$ covers the distance $D_y$ instead of the goal distance $D_g$, we describe the corrected speed $u'$ by the power law
\begin{equation}
\frac{u'}{u}=\Bigl(\frac{D_g}{D_y}\Bigr)^{p}.
\label{eq:correction}
\end{equation}
The exponent $p$ measures how strongly the speed changes in response to a given error. It equals one half under constant friction and one under linear damping. In our simulation, the exponent of the expert is 0.60 for the puck, which is slowed by friction, and 0.92 for the damped cart.

\paragraph{Familiar dynamics.}
On the eight training mechanisms, the exponents of the policies agree with those of the expert (\cref{fig:corrections}b). They also agree for constructed failures with the same speed, goal, and outcome on five of these mechanisms (\cref{tab:matched}). In a separate test, the pretrained policies solve 98\% of the tasks at their second attempt, compared with 84\% for a controller with the best single exponent (\cref{tab:controller}).

\paragraph{Changed dynamics.}
To test whether the policies infer the law from the outcomes or associate it with the object, we damp the puck and slow the cart by friction, without changing their appearance or the instructions. The policies encountered both laws in training, but each with a different object. Under the power law of \cref{eq:correction}, two failures at different speeds suffice to determine the exponent.

After two such failures, all five models change the speed in the correct direction in at least 99\% of the episodes, but the size of the change remains characteristic of the original dynamics (\cref{fig:corrections}c). Their exponents range from 0.56 to 0.57 for the damped puck, compared with 0.92 for the expert, and from 0.87 to 0.90 for the cart with friction, compared with 0.59 for the expert. The second failure changes these exponents by at most 0.02. They also remain nearly the same if Qwen3-VL 4B receives the exact distances of goals and outcomes as additional input, so errors in estimating these distances from images do not explain the result (\cref{tab:unseen}).

These results are consistent with policies that estimate physical parameters under a law associated with the object. In training, every object followed a single law, so a policy could minimize the loss without inferring it from the outcomes. Since corrections with the wrong exponent still reduce the error, repeated attempts can nevertheless succeed. At the fourth attempt, Qwen3-VL 4B solves 74\% of the tasks with all previous attempts as context and 99\% with only the latest one (\cref{tab:unseen_attempts}). Successful corrections therefore do not show that a policy has identified the law.

\paragraph{Held-out mechanisms.}
On the turntable and the cushion, which do not occur in training, the pretrained policies increase the speed after 92\% of the failures, although most of the failed attempts were too fast (\cref{fig:unseen}). With exact distances as input, Qwen3-VL 4B adjusts the speed in the correct direction after nearly every failure and solves 97\% of the turntable tasks at the fourth attempt. Estimating distances in unfamiliar scenes is thus a major source of error. On the cushion, the corrections remain too small.

\section{Language Models as Policies}
\label{sec:llm}

\begin{figure}[t]
\centering
\includegraphics[width=\columnwidth]{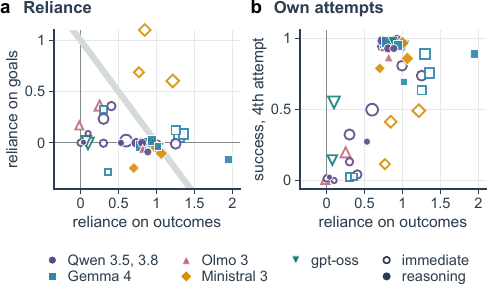}
\caption{\textbf{Reliance and success of 20 language models} with immediate answers (open markers) and after reasoning (filled markers). (a) Reliance on outcomes and on goals. On the gray line, the two sum to one. (b) Success at the fourth attempt with the previous attempts as context. Larger markers represent larger models.}
\label{fig:llm}
\end{figure}

Language models can act as in-context policies without any training on robot data if the demonstrations are written as text~\citep{mirchandani2023large,dipalo2024keypoint,yin2024incontext,vandermerwe2025incontext}. The prompt describes the task in words, and each demonstration states its goal, the speed of the robot, and the position at which the object came to rest. We evaluate 20 models with open weights and 0.8 to 122 billion parameters, which either answer immediately with a number or reason before they answer (\cref{app:llm}).

With immediate answers, some models copy the demonstrated speed, whereas others rely on outcomes or on both goals and outcomes (\cref{fig:llm}a). After reasoning, all models except the two smallest rely on outcomes and hardly on goals. Models with a higher reliance on outcomes generally succeed more often at the fourth attempt (\cref{fig:llm}b).

Although the prompt describes the mechanism, most models do not adapt their corrections to it. After reasoning, their median exponent is 0.50 for the puck and 0.53 for the cart, compared with 0.60 and 0.92 for the expert (\cref{tab:correction}), and they need more attempts than the robot policies.

\section{Related Work}
\label{sec:related}

\paragraph{In-context imitation.}
Several robot policies take demonstrations as context at test time~\citep{fu2025icrt,sridhar2025ricl,sridhar2025regent,vosylius2025instant,dipalo2024keypoint,xu2022prompting}. Recent studies analyze what information they extract~\citep{li2026incontext} and report that they follow their prompts step by step~\citep{patel2026what}, that retrieval quality does not predict their success~\citep{liu2026when}, and that masking the target actions reduces copying~\citep{yang2026icivla}. Successful demonstrations do not separate the influence of the intended goal from that of the observed outcome, which our interventions vary independently.

\paragraph{Adaptation to unknown dynamics.}
Policies can estimate unknown dynamics from their own recent states and actions~\citep{yu2017preparing,kumar2021rma,nagabandi2019learning,rakelly2019efficient,zintgraf2020varibad}, which recent work formulates as in-context learning~\citep{wang2026incontext,rufolo2026incontext,chen2026zeva,luo2026physicalworld,yang2026syncworld,vandermerwe2025incontext}. In these settings, the learner observes the outcomes of its own actions or of actions chosen to be informative. Demonstrations also reveal the intended goal, from which a policy can infer the dynamics that would make the demonstrated action appropriate, even if the observed motion contradicts them.

\paragraph{In-context learning and shortcuts.}
Transformers can implement learning algorithms~\citep{garg2022what,akyurek2023what,vonoswald2023transformers,bai2023transformers} or copy from the context~\citep{olsson2022incontext,reddy2024mechanistic}. Whether they infer a new task or retrieve one seen in training depends on the diversity of the training data~\citep{kirsch2022generalpurpose,raventos2023pretraining,chan2022data,raparthy2024generalization,park2025competition,goddard2025when}. Studies of language models replace the labels of in-context examples to test whether the model uses them~\citep{min2022rethinking,wei2023larger,pan2023what}. We apply this approach to physical demonstrations, for which we generate alternative outcomes by simulation. When several solutions fit the training data, inductive biases determine which one is learned~\citep{geirhos2020shortcut,damour2022underspecification}, and behavior cloning is prone to shortcuts such as copying the previous action~\citep{wen2020fighting,dehaan2019causal}. We identify when successful demonstrations allow them.

\section{Discussion and Conclusion}
\label{sec:discussion}

\paragraph{Training contexts.}
In-context imitation often selects successful demonstrations that resemble the current task~\citep{sridhar2025ricl,sridhar2025regent}. In our experiments, such contexts lead to copying. Demonstrations of other goals and a small share of imperfect executions, which imitation datasets often omit, lead policies to use the observed outcomes and to recover from failures. This suggests selecting demonstrations also for how much they reveal about the dynamics, in addition to their similarity to the task. Whether policies learn to identify the law of motion if the same object follows different laws in training remains to be tested.

\paragraph{Evaluation on robots.}
The same interventions can be implemented on physical robots. One could record the same push toward the same target on two surfaces with different friction. If the policy relies on outcomes, its next action should differ between the two recordings. This test could indicate whether a released model, whose training contexts are often unknown, tolerates imperfect demonstrations.

\paragraph{Scope.}
In each of our tasks, the motion depends on a single effective parameter, such as $\kappa$ in the sliding task. The robot policies estimate outcomes from images reliably only for the mechanisms seen in training. Systems with several interacting parameters remain to be studied.

\paragraph{Conclusion.}
Policies that achieve identical success rates on new goals can rely on different evidence from a demonstration and respond very differently to failures. Including imperfect demonstrations in training leads policies to use the observed outcomes and improves their ability to correct unsuccessful actions. When familiar objects follow a different law of motion, however, the policies change their speed in the correct direction but by an amount that is consistent with the original law. Success on new goals or after corrections therefore does not show which physics a policy has inferred. Controlled changes of the demonstrations and of the dynamics can reveal it.

\section*{AI Use Statement}
We used Claude (Anthropic) to produce and refine content of this paper, including the text, the related work and citations, the code, the experiments, the figures, the data, and the research ideas and conclusions. We also gave the full manuscript to Codex and ChatGPT (OpenAI) to obtain feedback in the style of a review and suggestions for the wording. Scripts compute the reported numbers from the evaluation files, the propositions were confirmed by numerical simulation, and the references were checked against their sources. We take full responsibility for all submitted content.

\section*{Impact Statement}
This work studies how robot policies use the physical information in demonstrations. Its main societal relevance is safety. A policy that copies its demonstrations or trusts the goals of its demonstrator can fail without warning when a demonstration is imperfect, and the interventions described here can reveal this before the policy is deployed near people. We do not foresee other consequences that must be highlighted here.

\bibliography{refs}
\bibliographystyle{icml2027}

\newpage
\appendix
\crefalias{section}{appendix}
\makeatletter\setlength{\@fptop}{0pt}\setlength{\@fpsep}{18pt}\setlength{\@fpbot}{0pt plus 1fil}\makeatother
\onecolumn
\section{Proofs}
\label{app:proofs}

\paragraph{Proof of \cref{prop:identify}.}
Write $\ell^\star$ for the expert's log impulse for the query. Because the expert stops the puck at the query distance, $d_q=\kappa e^{2\ell^\star}$. A demonstration aimed at the query distance is executed with log impulse $\ell_i=\ell^\star+\varepsilon_i$ and stops at $d_i=\kappa e^{2\ell_i}$, so $x_i=\log d_i-\log d_q=2\varepsilon_i$ and $\ell^\star=\ell_i-x_i/2$ for every $i$. The target is therefore a deterministic function of the context, the minimum of the expected squared loss is zero, and a predictor $f$ attains it if and only if $f=\ell_i-x_i/2$ almost surely under the training distribution of contexts. Other inputs of the policy, such as start points and directions, are independent of $\ell^\star$ given the demonstrations and do not change this.

Under the training distribution $x_i=2\varepsilon_i\in[-2a,2a]$. For $a=0$ every training context has $x_i=0$, and both $\ell_i$ and $\ell_i-x_i/2$ equal $\ell^\star$ on all of them. For $a>0$ the training contexts with $\ell_i-x_i/2$ equal across $i$ and $|x_i|\le 2a$ have positive density, so a minimizer equals $\ell_i-x_i/2$ on them, and a continuous minimizer also on their closure. This closure contains the contexts that a change of the physics with $|\log(\kappa'/\kappa)|\le 2a$ or a new goal with $|\log r|\le 2a$ produces. If the demonstrations recorded their goals, a new goal would also separate the recorded goal from the query's, which no training context shows; \cref{prop:minnorm} treats this case. Contexts with $|x_i|>2a$ have probability zero in training, so the loss places no constraint on $f$ there. \hfill$\square$

\paragraph{Proof of \cref{prop:minnorm}.}
Write $z=(\ell_i,o_i,s g_i,q)$ for the inputs of the predictor, with $o_i=\log d_i$, $g_i$ the log distance of the recorded goal and $q=\log d_q$, and $y=\ell_i-(o_i-q)/2$ for the expert's log impulse. Gradient descent on $\E[(w^\top z-y)^2]$ from $w=0$ changes $w$ only along $\E[(w^\top z-y)\,z]$, which lies in the span $S$ of the support of $z$. With a step size below $1/\lambda_{\max}(\E[zz^\top])$ it converges to the unique predictor in $S$ that attains the minimum loss, which is the minimum-norm predictor that attains it. Changing the outcomes moves $o_i$ by $\delta$ and the expert's log impulse by $-\delta/2$. Moving the goals moves $g_i$ by $\delta$, the input $s g_i$ by $s\delta$, and the log impulse of the goal-based reference by $-\delta/2$. The reliances on outcomes and on goals are therefore $-2w_o$ and $-2s w_g$.

Expert demonstrations of the same goal have $o_i=g_i=q$, so $S$ is spanned by $e_\ell$ and $(0,1,s,1)$, and $y=\ell_i$. The predictor $w=e_\ell$ attains zero loss and lies in $S$. It does not depend on $o_i$ or $g_i$, so both reliances are zero. Noisy demonstrations of the same goal have $g_i=q$ while $o_i-q$ varies, so $S$ is spanned by $e_\ell$, $e_o$ and $(0,0,s,1)$. Zero loss requires $w_\ell=1$, $w_o=-\frac12$ and $s w_g+w_q=\frac12$, and the predictor in $S$ has $(w_g,w_q)=\frac{1}{2(1+s^2)}(s,1)$. The reliances are $1$ and $-\rho$. Expert demonstrations of other goals have $g_i=o_i$ and $q$ independent of them, so $S$ is spanned by $e_\ell$, $e_q$ and $(0,1,s,0)$. Zero loss requires $w_\ell=1$, $w_q=\frac12$ and $w_o+s w_g=-\frac12$, and the predictor in $S$ has $(w_o,w_g)=-\frac{1}{2(1+s^2)}(1,s)$, so the reliances are $1-\rho$ and $\rho$. Noisy demonstrations of other goals let $o_i$, $g_i$ and $q$ vary independently, so the zero-loss predictor with $w_\ell=1$, $w_o=-\frac12$, $w_g=0$ and $w_q=\frac12$ is unique, and the reliances are $1$ and $0$.

In the policies the three log distances share one affine normalization. The free directions above lie within these inputs, so neither the normalization nor an intercept changes the reliances. With $m$ demonstrations, the predictor of \cref{prop:minnorm} receives the averages of $\ell_i$, $o_i$ and $g_i$ over the demonstrations, which satisfy the same relations as a single demonstration, so the derivation is unchanged. A predictor that weights each demonstration separately receives $(\ell_i,o_i,sg_i)$ for $i=1,\dots,m$ and $q$, and by symmetry its minimum-norm solution weights the demonstrations equally. In three of the four cases, every demonstration constrains its own weights as before, and the reliances are the same. With noisy demonstrations of the same goal, all recorded goals equal $q$, and the single constraint $s\sum_i w_{g,i}+w_q=\frac12$ has the minimum-norm solution $w_{g,i}=\frac{s}{2(1+ms^2)}$, $w_q=\frac{1}{2(1+ms^2)}$, so the reliance on goals is $-ms^2/(1+ms^2)$. Minimum-norm regression on sampled contexts with $m\in\{1,2,4,8\}$ reproduces all eight values for both predictors. \hfill$\square$

\paragraph{Contexts without demonstrations.}
We also train our policies on empty contexts, for which the action can be predicted only from the goal of the query. A predictor that must assign this goal the same weight with and without demonstrations can no longer copy and instead corrects the demonstrated action.

\begin{proposition}
\label{prop:empty}
Let the predictor of \cref{prop:minnorm} also be trained on empty contexts, with the same weight on the query's goal as with demonstrations. The reliances on outcomes and on goals then converge to $(1-\rho,\rho)$ for the same goal and an expert, to $(1,0)$ for the same goal with noise, and to the values of \cref{prop:minnorm} for other goals.
\end{proposition}

\emph{Proof.} On empty contexts the predictor is $w_q q+b_0$, with an intercept $b_0$ of its own. There the expert's log impulse is $(q-\log\kappa)/2$ with $\log\kappa$ independent of $q$, so the loss on empty contexts is minimized only by $w_q=\frac12$. The minimizers of the total loss are the predictors with $w_q=\frac12$ that attain zero loss on the other contexts, and gradient descent from zero converges to the one of minimum norm, as before. For expert demonstrations of the same goal, zero loss requires $w_\ell=1$ and $w_o+s w_g+w_q=0$, hence $w_o+s w_g=-\frac12$, whose minimum-norm solution $(w_o,w_g)=-\frac{1}{2(1+s^2)}(1,s)$ has reliances $1-\rho$ and $\rho$. For noisy demonstrations of the same goal, $s w_g+w_q=\frac12$ gives $w_g=0$ and the reliances $1$ and $0$. For demonstrations of other goals, $w_q=\frac12$ holds already without empty contexts. \hfill$\square$

A transformer can condition the weight of the query's goal on the presence of demonstrations. The transformers in this paper largely behave as \cref{prop:minnorm} predicts, although their training includes empty contexts. In \cref{app:slide}, we test \cref{prop:empty} with a network without attention.

\paragraph{Repeated inputs.}
If the goal enters the input $k$ times at scale one, the minimum-norm predictor is the same as for a single copy at scale $\sqrt{k}$, so $\rho=k/(1+k)$.

\paragraph{Mixtures of expert and noisy contexts.}
Suppose that a share $p>0$ of the contexts is noisy, that all others contain expert demonstrations of the same goal, and that goals are not recorded. Then $o_i-q$ varies in training, and the predictor that corrects the action by the outcome is the unique minimizer. The rate at which gradient descent learns the correction is proportional to the second moment of $o_i-q$ and therefore to $p$. With a small share of noisy contexts, gradient descent thus learns the same correction more slowly.

\paragraph{Sum of the reliances.}
Consider a linear predictor with $w_\ell=1$ and reliances $\beta_o$ and $\beta_g$, which predicts $\ell_i-\frac12(\beta_o o_i+\beta_g g_i)+w_q q$. On successful demonstrations $o_i=g_i$, and the prediction equals the expert's for every demonstrated distance and every query if and only if $\beta_o+\beta_g=1$ and $w_q=\frac12$. Success on new goals thus constrains only the sum of the reliances. For other policies, the slope of the response to the joint change of \cref{sec:interventions} is one whenever the policy solves new goals, and the sum of the two reliances equals this slope if the two responses are additive. In the sliding task, the sum, averaged over the training runs, lies between 0.99 and 1.01 for all training contexts with demonstrations of other goals and recorded goals. For the pushing policies that observe states and were trained on demonstrations of other goals, it lies between 0.87 and 1.13 with the default network (\cref{tab:push,tab:push_extra}).

\clearpage
\section{Sliding Task}
\label{app:slide}

\paragraph{Physics and episodes.}
Friction $\mu\in[0.05,0.6]$ and mass $m\in[0.05,0.2]$\,kg are drawn log-uniformly per episode, so $\kappa=1/(2\mu g m^2)$ lies between 2.1 and 408. Goal distances are log-uniform in $[0.05,0.6]$\,m, start points uniform in a square of side 0.6\,m, and directions uniform. A demonstration aimed at distance $d$ uses the expert impulse of magnitude $\sqrt{d/\kappa}$ in a random direction, multiplied by $e^{a u}$ with $u\sim\mathcal{U}[-1,1]$ when it is executed with noise $a$; its stopping point is computed from the law of friction. For demonstrations of other goals, the demonstrated distances are drawn independently of the query. To control the range of deviations, some policies are instead trained on distances $d_q e^{b u}$ with spread $b$ and $u\sim\mathcal{U}[-1,1]$.

\paragraph{Policy and training.}
A demonstration is encoded by its start point, the displacement to its stopping point, its impulse, and the logarithms of the two magnitudes, and the query by its start point, the goal displacement, and its log magnitude. If the demonstrations record their goals, each also receives the displacement to its goal and its log magnitude; these are the features that the scale $s$ multiplies. Demonstrations and query are embedded by two-layer MLPs and processed without positional embeddings by four pre-norm transformer layers of width 128 with four heads. An MLP maps the output at the query token to the standardized log impulse and an unnormalized direction. The loss is the squared error of the log impulse plus one minus the cosine between the directions. Training uses AdamW with learning rate $3\cdot10^{-4}$, weight decay 0.01, 1000 warm-up steps and cosine decay, batches of 512 freshly sampled episodes for 30{,}000 steps, and a number of demonstrations drawn per batch between zero and eight.

\paragraph{Evaluation.}
Every test uses 4096 fixed episodes with eight demonstrations, and the tables of this appendix report means over three training runs. The interventions start from contexts of expert demonstrations of the same goal. The changed physics is drawn jointly with the query distance so that $\kappa'/\kappa$ lies within $[1/8,8]$ and the new stopping points stay within the training range of distances; moved goals are drawn in the same way. We estimate each reliance by least-squares regression through the origin of the change of the policy's log impulse on the change of the reference's, which is $-\frac12\log(\kappa'/\kappa)$ when outcomes change and $-\frac12\log\lambda$ when goals move by a factor $\lambda$. For new goals, the demonstrated distance is drawn so that both it and $r$ times it stay within the training range, and the mean success is taken over twelve ratios between $1/8$ and $8$ other than one. Noisy demonstrations are demonstrations of the same goal executed with noise $0.5$.

\paragraph{Control for context use.}
A policy that ignores its context would also have a reliance of zero on outcomes and goals. As a control, we replace the demonstrations by expert demonstrations of the same goals under $\theta'$. Every policy that uses its context should respond fully to this change. The slope of this response is 1.00 for every sliding policy whose training varies the physics continuously, between 1.01 and 1.04 for pushing policies that observe states, and between 0.81 and 1.17 for those that receive images.

\begin{figure}[h!]
\centering
\includegraphics{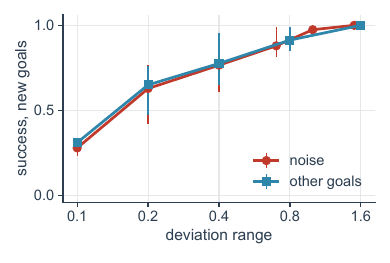}
\caption{\textbf{Range of the outcome deviations in training.} Mean success on new goals for sliding policies trained on noisy demonstrations of the same goal ($2a$ for noise $a$) and on expert demonstrations of other goals (spread $b$).}
\label{fig:deviations}
\end{figure}

\paragraph{Range and source of the deviations.}
Outcomes in training can deviate from the goal of the query because of noise or because the demonstrations have other goals. Noise $a$ and goals with spread $2a$ produce the same range of deviations $x_i$, and the policies trained on them achieve similar success rates on new goals (\cref{fig:deviations}).

\paragraph{Representation, training length, and network size.}
\Cref{tab:slide_extra} compares the default policies with policies that receive raw coordinates without logarithms, that are trained for 100{,}000 steps, or that have eight layers of width 256. All of them copy if they are trained on expert demonstrations of the same goal. With noise $0.1$, their success differs outside the range for which \cref{prop:identify} determines the action. The larger network generalizes to a wider range of goal distances, whereas longer training does not extend this range. With the default noise of $0.5$, policies that receive raw coordinates solve fewer of the closest and farthest goals than the default policies.

\begin{table}[h!]
\caption{\textbf{Sliding policies with other representations, training lengths, and sizes.} Error of the log impulse on the training distribution, reliance on outcomes, and success at $r$ times the demonstrated distance.}
\label{tab:slide_extra}
\centering
\small
\begin{tabular}{@{}llcccccccc@{}}
\toprule
 & & & reliance on & \multicolumn{6}{c}{success at goal ratio $r$} \\
\cmidrule(l){5-10}
training contexts & policy & error & outcomes & $\nicefrac18$ & $\nicefrac14$ & $\nicefrac12$ & 2 & 4 & 8 \\
\midrule
same goal, expert & default & $0.001$ & $0.18$ & $0.00$ & $0.00$ & $0.00$ & $0.00$ & $0.00$ & $0.00$ \\
 & raw coordinates & $0.003$ & $0.27$ & $0.00$ & $0.00$ & $0.00$ & $0.00$ & $0.00$ & $0.00$ \\
 & longer training & $0.001$ & $0.08$ & $0.00$ & $0.00$ & $0.00$ & $0.00$ & $0.00$ & $0.00$ \\
 & larger network & $0.001$ & $0.17$ & $0.00$ & $0.00$ & $0.00$ & $0.00$ & $0.00$ & $0.00$ \\
same goal, noise 0.1 & default & $0.002$ & $0.92$ & $0.60$ & $0.74$ & $0.98$ & $0.82$ & $0.26$ & $0.02$ \\
 & longer training & $0.001$ & $0.90$ & $0.42$ & $0.79$ & $0.94$ & $0.67$ & $0.18$ & $0.05$ \\
 & larger network & $0.002$ & $0.95$ & $0.73$ & $0.86$ & $1.00$ & $0.87$ & $0.44$ & $0.12$ \\
same goal, noisy & default & $0.002$ & $1.00$ & $0.99$ & $1.00$ & $1.00$ & $1.00$ & $1.00$ & $0.76$ \\
 & raw coordinates & $0.004$ & $0.98$ & $0.45$ & $0.89$ & $1.00$ & $1.00$ & $0.98$ & $0.49$ \\
other goals, expert & default & $0.002$ & $1.00$ & $1.00$ & $1.00$ & $1.00$ & $1.00$ & $1.00$ & $1.00$ \\
 & raw coordinates & $0.004$ & $1.00$ & $1.00$ & $1.00$ & $1.00$ & $1.00$ & $0.99$ & $0.98$ \\
\bottomrule
\end{tabular}
\end{table}

\paragraph{Scaled and repeated goal features.}
To test \cref{prop:minnorm}, we multiply the three goal features by $s$ or enter them $k$ times and leave everything else unchanged. \Cref{tab:minnorm_all} compares the transformers with the predictions, where $k$ copies correspond to $\rho=k/(1+k)$. For expert demonstrations of other goals, both manipulations change the two reliances as predicted. For noisy demonstrations of the same goal, the measured reliance on goals stays between $-0.6$ and $-0.8$ at every scale. The predictions vary more strongly with $s$, both for averaged and for separately weighted demonstrations.

\begin{table}[h!]
\caption{\textbf{Reliance when the goal enters at scale $s$ or $k$ times}, predicted by \cref{prop:minnorm} for averaged demonstrations and measured for transformers, with the success of the same policies.}
\label{tab:minnorm_all}
\centering
\small
\begin{tabular}{@{}llcccccc@{}}
\toprule
 & & \multicolumn{2}{c}{reliance on outcomes} & \multicolumn{2}{c}{reliance on goals} & \multicolumn{2}{c}{success} \\
\cmidrule(lr){3-4}\cmidrule(lr){5-6}\cmidrule(l){7-8}
training contexts & goal input & predicted & measured & predicted & measured & new goals & noisy demos \\
\midrule
other goals, expert & $s=\nicefrac14$ & $0.94$ & $0.86$ & $0.06$ & $0.14$ & $1.00$ & $1.00$ \\
 & $s=\nicefrac12$ & $0.80$ & $0.73$ & $0.20$ & $0.28$ & $1.00$ & $0.88$ \\
 & $s=1$ & $0.50$ & $0.50$ & $0.50$ & $0.51$ & $1.00$ & $0.60$ \\
 & $s=2$ & $0.20$ & $0.23$ & $0.80$ & $0.77$ & $1.00$ & $0.33$ \\
 & $s=4$ & $0.06$ & $0.11$ & $0.94$ & $0.89$ & $1.00$ & $0.25$ \\
 & $k=2$ & $0.33$ & $0.32$ & $0.67$ & $0.67$ & $1.00$ & $0.44$ \\
 & $k=4$ & $0.20$ & $0.20$ & $0.80$ & $0.79$ & $1.00$ & $0.36$ \\
same goal, noisy & $s=\nicefrac14$ & $1.00$ & $1.01$ & $-0.06$ & $-0.63$ & $0.00$ & $1.00$ \\
 & $s=1$ & $1.00$ & $1.00$ & $-0.50$ & $-0.74$ & $0.00$ & $1.00$ \\
 & $s=4$ & $1.00$ & $1.00$ & $-0.94$ & $-0.79$ & $0.00$ & $1.00$ \\
 & $k=4$ & $1.00$ & $1.00$ & $-0.80$ & $-0.78$ & $0.00$ & $1.00$ \\
\bottomrule
\end{tabular}
\end{table}

\paragraph{Architectures and empty contexts.}
To test \cref{prop:empty}, we train a DeepSets network~\citep{zaheer2017deep} of similar size, which has no attention and combines the query with an average over the demonstrations. It embeds every demonstration with a three-layer MLP of width 256, averages the embeddings (zero without demonstrations), and maps the average and the embedded query to the action with a three-layer MLP of width 512; it is trained like the transformers. \Cref{tab:arch} lists both networks and the policies trained without empty contexts, whose contexts hold one to eight demonstrations. After training on expert demonstrations of the same goal, the transformer copies. The DeepSets network relies almost entirely on outcomes, or on both outcomes and goals if the demonstrations record their goals, close to the values of \cref{prop:empty} for $\rho=0$ and $\rho=\nicefrac12$. This difference is caused by the empty contexts, since both networks copy if they are trained without them.

\begin{table}[h!]
\caption{\textbf{Sliding policies by architecture and training contexts.} ``Goals'' marks policies whose demonstrations record their goals. Reliance, mean success on new goals and with noisy demonstrations, and success at the second and fourth attempt with the previous attempts as context.}
\label{tab:arch}
\centering
\small
\begin{tabular}{@{}lllcccccc@{}}
\toprule
 & & empty & \multicolumn{2}{c}{reliance on} & \multicolumn{2}{c}{success} & \multicolumn{2}{c}{own attempts} \\
\cmidrule(lr){4-5}\cmidrule(lr){6-7}\cmidrule(l){8-9}
network & training contexts & contexts & outcomes & goals & new goals & noisy demos & second & fourth \\
\midrule
transformer & same goal, expert & yes & $0.18$ & $0.00$ & $0.00$ & $0.32$ & $0.09$ & $0.11$ \\
 &  & no & $0.06$ & $0.00$ & $0.00$ & $0.37$ & $0.06$ & $0.06$ \\
 & same goal, 1\% noisy & yes & $0.70$ & $0.00$ & $0.19$ & $0.98$ & $0.29$ & $0.73$ \\
 & \quad 100{,}000 steps & yes & $0.80$ & $0.00$ & $0.43$ & $1.00$ & $0.57$ & $0.82$ \\
 & same goal, expert, goals & yes & $0.10$ & $0.13$ & $0.00$ & $0.27$ & $0.08$ & $0.09$ \\
 & same goal, noisy, goals & yes & $1.00$ & $-0.74$ & $0.00$ & $1.00$ & $0.98$ & $1.00$ \\
 & other goals, expert, goals & yes & $0.50$ & $0.51$ & $1.00$ & $0.60$ & $0.15$ & $0.25$ \\
 & other goals, noisy, goals & yes & $1.00$ & $0.00$ & $1.00$ & $1.00$ & $0.98$ & $1.00$ \\
\midrule
DeepSets & same goal, expert & yes & $0.99$ & $0.00$ & $0.66$ & $1.00$ & $0.65$ & $0.92$ \\
 &  & no & $0.18$ & $0.00$ & $0.00$ & $0.44$ & $0.07$ & $0.08$ \\
 & same goal, noisy & yes & $1.00$ & $0.00$ & $1.00$ & $1.00$ & $0.99$ & $1.00$ \\
 & other goals, expert & yes & $1.00$ & $0.00$ & $1.00$ & $1.00$ & $0.99$ & $1.00$ \\
 & same goal, expert, goals & yes & $0.43$ & $0.57$ & $0.64$ & $0.60$ & $0.13$ & $0.20$ \\
 & same goal, noisy, goals & yes & $1.00$ & $-0.01$ & $0.67$ & $1.00$ & $0.99$ & $1.00$ \\
 & other goals, expert, goals & yes & $0.45$ & $0.55$ & $1.00$ & $0.64$ & $0.14$ & $0.22$ \\
 & other goals, noisy, goals & yes & $1.00$ & $0.00$ & $1.00$ & $1.00$ & $0.99$ & $1.00$ \\
\bottomrule
\end{tabular}
\end{table}

\paragraph{World models.}
We also train world models with the architecture and size of the policies, which receive the same demonstrations. The query of a world model is a start point and an impulse, encoded by its components and the normalized log magnitude. The model predicts the normalized log stopping distance and is trained with a squared loss and the optimizer and schedule of the policies. In training, the query impulses are those of the expert for the query goals, or these impulses with the log magnitude shifted by $\mathcal{U}[-0.75,0.75]$. The planner evaluates the model on 801 evenly spaced log impulses, over an interval centered on the expert impulses of training and 2.5 times as wide as their range, and selects the one whose predicted distance is closest to the goal distance. The slope in \cref{tab:wm} regresses the change of the predicted log distance on the change of the true one when the demonstrated impulse is scaled by $e^{u}$ with $u\in[-1,1]$.

\begin{figure}[h!]
\centering
\includegraphics{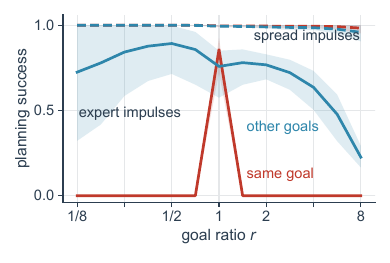}
\caption{\textbf{Planning with in-context world models} that were trained on the expert's impulses (solid) or on impulses spread around them (dashed), with demonstrations of the same goal (red) or of other goals (blue). The query distance is $r$ times the demonstrated distance.}
\label{fig:wm}
\end{figure}

If the training impulses are those of the expert and the demonstrations have the same goal as the query, the distance to be predicted always equals the distance in the context. The model then learns to repeat this distance. It predicts without error but does not respond to the impulse, and planning with it fails on every new goal (\cref{fig:wm}). If the training impulses are spread around those of the expert, the predictions agree with the law of friction, and planning succeeds on almost every goal. The variety of the training impulses thus determines which decisions a world model supports, although the training error does not indicate this. Related work also argues that prediction error is a poor measure of how well a model supports decisions~\citep{farahmand2017valueaware,grimm2020value,lambert2020objective}, and that the visual quality of a world model does not guarantee success on a task~\citep{zhang2026worldinworld,yu2026how}.

\begin{table}[h!]
\caption{\textbf{In-context world models} by the impulses and demonstrations of their training. Mean absolute error of the log stopping distance on the training distribution, slope of the prediction in the impulse, and success of planning at the demonstrated distance and on new goals.}
\label{tab:wm}
\centering
\small
\begin{tabular}{@{}llcccc@{}}
\toprule
 & & & & \multicolumn{2}{c}{planning success} \\
\cmidrule(l){5-6}
impulses & demonstrations & error & impulse slope & same goal & new goals \\
\midrule
expert & same goal & $0.000$ & $0.01$ & $0.86$ & $0.00$ \\
expert & other goals & $0.002$ & $0.67$ & $0.76$ & $0.72$ \\
spread & same goal & $0.002$ & $0.99$ & $1.00$ & $1.00$ \\
spread & other goals & $0.002$ & $0.99$ & $0.99$ & $0.99$ \\
\bottomrule
\end{tabular}
\end{table}

\begin{figure}[h!]
\centering
\includegraphics{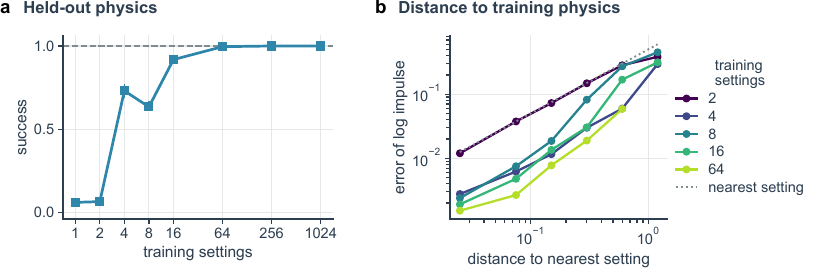}
\caption{\textbf{Sliding policies trained on a finite number of physical settings.} (a) Success under held-out physics; the dashed line is the policy trained on continuously drawn physics. (b) Error of the log impulse against the distance in $\log\kappa$ to the nearest training setting; the dotted line is the reference that selects this setting.}
\label{fig:pools}
\end{figure}

\paragraph{Number of physical settings in training.}
A policy trained on few physical settings could learn to recognize them instead of inferring $\kappa$. To test this, we train policies on expert demonstrations of other goals with a finite set of settings and evaluate them on continuously drawn physics (\cref{fig:pools}). We compare them with a reference that selects the training setting closest to the one implied by the context. The error of this reference in the log impulse is half the distance in $\log\kappa$ to the nearest training setting. Policies trained on two settings behave like the reference. With four or more settings, their error is far smaller near the training settings and approaches the error of the reference only at large distances. Policies trained on 16 settings solve 92\% of the queries under held-out physics, and policies trained on at least 64 settings solve nearly all of them. This number is far smaller than the number of tasks that transformers require in linear regression~\citep{raventos2023pretraining}. A possible reason is that the correction $\ell_i-x_i/2$ is the same for every physical setting.

\clearpage
\section{Manipulation Tasks}
\label{app:strike}

\paragraph{Simulation.}
The robot is the Franka Panda model of MuJoCo Menagerie~\citep{zakka2022menagerie}. Its fingers remain open, and only the two fingertips collide with objects. An action is a chunk of ten velocities of the tool, one every 50\,ms, which differential inverse kinematics turns into joint velocities every 10\,ms; the physics step is 1\,ms. At the start of an episode the fingers are right behind the object. The expert accelerates the tool along the strike direction for 0.3\,s and then stops it, so the object leaves the fingers with approximately the peak speed of the tool and then moves freely. \Cref{tab:strike_tasks} lists the ten mechanisms with their hidden parameters and goals. The outcome is the position at which the object comes to rest, measured along its path from the start, or from the cushion in the task with a cushion. An episode succeeds if the outcome lies within 10\% of the goal plus 5\,mm, or plus 0.02\,rad for rotations.

\begin{table}[h!]
\caption{\textbf{Manipulation tasks.} Hidden parameter with its range, range of the goals, and the factor by which the release speed for the geometric mean of the goals changes over the range of the parameter. Policies are trained on the first eight tasks.}
\label{tab:strike_tasks}
\centering
\small
\begin{tabular}{@{}lllll@{}}
\toprule
task & motion after the strike & hidden parameter & goals & speed factor \\
\midrule
puck & slides on the table & friction coefficient, 0.03 to 0.18 & 14 to 42\,cm & 2.1 \\
ball & rolls on the table & rolling resistance, 0.3 to 1.8\,m/s$^2$ & 14 to 42\,cm & 2.1 \\
drawer & slides in rails & friction of the rails, 0.3 to 1.8\,N & 14 to 42\,cm & 2.1 \\
cart & rolls on a track & time constant of the damping, 0.35 to 1.05\,s & 14 to 42\,cm & 2.0 \\
wagon & rolls on a track & mass, 0.7 to 2.4\,kg & 14 to 42\,cm & 2.2 \\
door & swings on a hinge & time constant of the damping, 0.35 to 1.05\,s & 0.60 to 1.65\,rad & 2.2 \\
ramp & slides up an incline of 4 degrees & friction coefficient, 0.12 to 0.35 & 8 to 20\,cm & 1.2 \\
billiard & a second puck slides after a collision & mass of the second puck, 0.1 to 0.5\,kg & 8 to 25\,cm & 1.6 \\
\midrule
turntable & spins on a bearing & friction of the bearing, 1.5 to 9\,rad/s$^2$ & 0.80 to 2.60\,rad & 2.9 \\
cushion & rebounds from a cushion & coefficient of restitution, 0.35 to 0.9 & 4 to 12\,cm & 1.3 \\
\bottomrule
\end{tabular}
\end{table}

\paragraph{Demonstrations.}
In every episode, we randomize the start point, the strike direction within 10 degrees, and the colors of the object, the goal marker, and the table, and we slightly vary the light and the camera. The camera image has $384\times224$ pixels. The expert finds the peak speed that reaches the goal by simulation and misses the goal by less than 1\% on average. A noisy execution multiplies this speed by $e^{0.25\xi}$ with $\xi\sim\mathcal{U}[-1,1]$. For every training task we draw 4000 values of the hidden parameter log-uniformly. Each value comes with six goals spread over their range and five episodes per goal, and every episode is recorded once by the expert and once with noise. This gives 960{,}000 expert and as many noisy demonstrations. A demonstration is stored as the image of the start, the action chunk, and the image of the outcome, and both images show the goal as a colored line.

\paragraph{Policies.}
All policies have the architecture of Qwen3-VL~\citep{bai2025qwen3vl}. The input sequence consists of an instruction such as ``Slide the puck so that it stops at the line'', four episodes, and the query. An episode contributes the image of its start, a query token, a token that embeds the executed action chunk with a two-layer MLP, and the image of its outcome; the query contributes the image of its start and a query token. An image takes 84 tokens. A two-layer MLP maps the output at a query token to the action chunk, represented by the logarithm of its peak speed and by the chunk divided by this speed. Since attention is causal, one pass yields the predictions after zero, one, two, three, and four demonstrations, and training uses all of them with weight one, except for the first with weight 0.1. The loss is the squared error of the standardized log speed plus the squared error of the normalized chunk relative to its squared length. The weights of the pretrained models are frozen, and all linear layers of the vision encoder and the language model receive adapters of rank 32~\citep{hu2022lora}. With AdamW, learning rate $2\cdot10^{-4}$, 500 warm-up steps and cosine decay, we train for 6000 steps with batches of 32 sequences. The network without pretraining has the same architecture with six vision layers of width 384 and twelve decoder layers of width 768, 116 million parameters in total; all of them are trained for 15{,}000 steps with learning rate $3\cdot10^{-4}$, 2000 warm-up steps, and batches of 64 sequences. Training one policy on one GPU, in most cases an NVIDIA RTX PRO 6000, took between 0.5 and 3 hours for this network and between 1.6 and 9 hours for the pretrained models.

\paragraph{Weaker goal markers.}
To vary the scale of the goal in the input, we weaken the marker in the images of the demonstrations and keep the normal one in the query. The weaker marker is half as wide and semi-transparent, and we scale the difference that it makes to the image by 1, 0.4, 0.2, 0.1, or 0. The strength of a marker is the norm of this difference relative to that of the normal marker, which gives 46, 18, 9, 5, and 0\%. In this case, the loss excludes the predictions for the demonstrations themselves, and we sample the number of demonstrations before the query for each batch.

\paragraph{Tests.}
We evaluate each task on 256 episodes with new hidden parameters. A test episode consists of a query and of the contexts for all interventions and tests. Each context contains four demonstrations, except in the test with a single noisy demonstration and in the test with the policy's own attempts. To change the outcomes, we execute the recorded action chunks again under another hidden parameter, which then also holds for the query. We draw this parameter such that the predicted outcome changes by at least 15\% and stays in the image, and we exclude the 0.4\% of the episodes in which an object nevertheless leaves the image from the reliance on outcomes. To move the goals, we render the same recordings with the marker at $\lambda$ times the goal, with $\lambda$ between 0.6 and 1.7. New goals lie at 0.5, 0.71, 1.41, or 2 times the demonstrated distance. The predicted chunks are executed in simulation. The change of the action is that of its log peak speed. The reference for changed outcomes is the expert under the changed parameter. The reference for moved goals infers the parameter from the recorded speed and the new goal with a table of simulated outcomes. The reliance is computed from the episodes in which the reference changes its log speed by at most 0.25, the range of the noise in training, which holds for about 60\% of them. If we include all episodes, the reliance on outcomes of policies trained with at least 5\% noisy contexts is lower, between 0.67 and 0.94, because their response saturates. In the test with its own attempts, the policy makes the first attempt without demonstrations and then receives all previous attempts at the same query with their outcomes.

\paragraph{Reference policies.}
Three reference policies implement the strategies of \cref{sec:uses}. They receive the recorded numbers instead of images, and their results agree with \cref{tab:predictions}. The copying policy uses the mean log speed of the demonstrations, and the goal-based and the outcome-based policy infer the hidden parameter with the tables. Without demonstrations, all three act like an expert that assumes the geometric mean of the parameter range.

\paragraph{Results.}
\Cref{tab:strike} lists the results of all models on the training tasks, and \cref{tab:strike_held} lists the results on the two held-out tasks. \Cref{tab:strike_sweep} shows the effect of the share of noisy contexts and of the strength of the goal marker. With a marker strength of 5\%, the reliance on outcomes is 0.93 and 0.94 in two training runs and 0.58 in the third. \Cref{tab:strike_tasks_rel} gives the reliance for each task. The pattern is the same on all eight training tasks. On the held-out tasks, policies trained on noisy demonstrations respond to changed outcomes weakly or in the wrong direction, and policies trained on expert demonstrations of other goals respond little to moved goals.

\begin{table}[h!]
\caption{\textbf{Policies on the training tasks}, by model and training contexts, and reference policies. Reliance, success with expert demonstrations of the same goal, on new goals, with one noisy demonstration, and after changed outcomes, and success at the first, second, and fourth attempt with the previous attempts as context.}
\label{tab:strike}
\centering
\small
\setlength{\tabcolsep}{4pt}
\begin{tabular}{@{}llccccccccc@{}}
\toprule
 & & \multicolumn{2}{c}{reliance on} & \multicolumn{4}{c}{success} & \multicolumn{3}{c}{own attempts} \\
\cmidrule(lr){3-4}\cmidrule(lr){5-8}\cmidrule(l){9-11}
model & training contexts & outcomes & goals & same & new & noisy & changed & first & second & fourth \\
\midrule
Qwen3-VL 2B & same goal, expert & $0.00$ & $0.00$ & $1.00$ & $0.00$ & $0.35$ & $0.04$ & $0.32$ & $0.32$ & $0.32$ \\
 & same goal, noisy & $0.99$ & $-0.96$ & $1.00$ & $0.00$ & $0.99$ & $0.78$ & $0.32$ & $0.95$ & $1.00$ \\
 & other goals, expert & $0.11$ & $0.84$ & $1.00$ & $1.00$ & $0.42$ & $0.08$ & $0.32$ & $0.37$ & $0.39$ \\
 & other goals, 20\% noisy & $0.99$ & $0.00$ & $1.00$ & $1.00$ & $0.99$ & $0.84$ & $0.32$ & $0.97$ & $1.00$ \\
 & other goals, noisy & $0.99$ & $0.00$ & $1.00$ & $1.00$ & $0.99$ & $0.88$ & $0.32$ & $0.99$ & $1.00$ \\
\midrule
Qwen3-VL 4B & same goal, expert & $0.00$ & $0.00$ & $1.00$ & $0.00$ & $0.35$ & $0.04$ & $0.32$ & $0.32$ & $0.32$ \\
 & same goal, noisy & $0.99$ & $-0.97$ & $1.00$ & $0.00$ & $0.99$ & $0.78$ & $0.32$ & $0.96$ & $1.00$ \\
 & other goals, expert & $0.11$ & $0.84$ & $1.00$ & $1.00$ & $0.42$ & $0.08$ & $0.32$ & $0.37$ & $0.40$ \\
 & other goals, 20\% noisy & $0.97$ & $0.01$ & $1.00$ & $1.00$ & $0.99$ & $0.85$ & $0.32$ & $0.98$ & $1.00$ \\
 & other goals, noisy & $0.98$ & $0.01$ & $1.00$ & $1.00$ & $0.99$ & $0.88$ & $0.32$ & $0.99$ & $1.00$ \\
\midrule
Qwen3-VL 8B & same goal, expert & $0.00$ & $0.00$ & $1.00$ & $0.00$ & $0.35$ & $0.04$ & $0.32$ & $0.32$ & $0.32$ \\
 & same goal, noisy & $0.99$ & $-0.96$ & $1.00$ & $0.00$ & $0.99$ & $0.78$ & $0.32$ & $0.96$ & $1.00$ \\
 & other goals, expert & $0.06$ & $0.91$ & $1.00$ & $1.00$ & $0.38$ & $0.06$ & $0.32$ & $0.35$ & $0.36$ \\
 & other goals, 20\% noisy & $0.98$ & $0.00$ & $1.00$ & $1.00$ & $0.99$ & $0.83$ & $0.32$ & $0.98$ & $1.00$ \\
 & other goals, noisy & $0.99$ & $0.01$ & $1.00$ & $1.00$ & $0.99$ & $0.88$ & $0.32$ & $0.99$ & $1.00$ \\
\midrule
Xiaomi-Robotics-0 4B & same goal, expert & $0.00$ & $0.00$ & $1.00$ & $0.00$ & $0.35$ & $0.04$ & $0.32$ & $0.32$ & $0.32$ \\
 & same goal, noisy & $1.00$ & $-0.96$ & $1.00$ & $0.00$ & $0.99$ & $0.79$ & $0.32$ & $0.97$ & $1.00$ \\
 & other goals, expert & $0.07$ & $0.89$ & $1.00$ & $1.00$ & $0.40$ & $0.06$ & $0.32$ & $0.36$ & $0.37$ \\
 & other goals, 20\% noisy & $0.97$ & $0.02$ & $1.00$ & $1.00$ & $0.99$ & $0.82$ & $0.33$ & $0.97$ & $1.00$ \\
 & other goals, noisy & $0.99$ & $0.01$ & $1.00$ & $1.00$ & $0.99$ & $0.87$ & $0.32$ & $0.98$ & $1.00$ \\
\midrule
from scratch & same goal, expert & $0.00$ & $0.00$ & $1.00$ & $0.00$ & $0.35$ & $0.04$ & $0.32$ & $0.32$ & $0.32$ \\
 & same goal, noisy & $0.99$ & $-0.91$ & $1.00$ & $0.00$ & $0.99$ & $0.84$ & $0.32$ & $0.98$ & $1.00$ \\
 & other goals, expert & $0.12$ & $0.85$ & $1.00$ & $1.00$ & $0.40$ & $0.07$ & $0.32$ & $0.36$ & $0.39$ \\
 & other goals, 20\% noisy & $0.97$ & $0.03$ & $1.00$ & $1.00$ & $0.99$ & $0.92$ & $0.32$ & $0.99$ & $1.00$ \\
 & other goals, noisy & $0.99$ & $0.01$ & $1.00$ & $1.00$ & $1.00$ & $0.96$ & $0.32$ & $0.99$ & $1.00$ \\
\midrule
reference & copying & $0.00$ & $0.00$ & $1.00$ & $0.00$ & $0.35$ & $0.04$ & $0.33$ & $0.33$ & $0.33$ \\
 & goal-based & $0.00$ & $1.00$ & $1.00$ & $1.00$ & $0.35$ & $0.04$ & $0.33$ & $0.33$ & $0.33$ \\
 & outcome-based & $1.00$ & $0.00$ & $1.00$ & $1.00$ & $0.99$ & $1.00$ & $0.33$ & $0.99$ & $1.00$ \\
\bottomrule
\end{tabular}
\end{table}

\begin{table}[h!]
\caption{\textbf{Policies on the held-out tasks}, turntable and cushion. Columns as in \cref{tab:strike}.}
\label{tab:strike_held}
\centering
\small
\setlength{\tabcolsep}{4pt}
\begin{tabular}{@{}llccccccccc@{}}
\toprule
 & & \multicolumn{2}{c}{reliance on} & \multicolumn{4}{c}{success} & \multicolumn{3}{c}{own attempts} \\
\cmidrule(lr){3-4}\cmidrule(lr){5-8}\cmidrule(l){9-11}
model & training contexts & outcomes & goals & same & new & noisy & changed & first & second & fourth \\
\midrule
Qwen3-VL 2B & same goal, expert & $0.00$ & $0.00$ & $1.00$ & $0.00$ & $0.27$ & $0.07$ & $0.17$ & $0.18$ & $0.17$ \\
 & same goal, noisy & $-0.03$ & $-0.14$ & $0.04$ & $0.19$ & $0.12$ & $0.19$ & $0.17$ & $0.12$ & $0.07$ \\
 & other goals, expert & $0.02$ & $0.11$ & $0.69$ & $0.09$ & $0.26$ & $0.15$ & $0.17$ & $0.16$ & $0.15$ \\
 & other goals, 20\% noisy & $0.08$ & $0.18$ & $0.05$ & $0.19$ & $0.12$ & $0.15$ & $0.17$ & $0.10$ & $0.06$ \\
 & other goals, noisy & $0.10$ & $0.17$ & $0.06$ & $0.16$ & $0.11$ & $0.13$ & $0.16$ & $0.09$ & $0.04$ \\
\midrule
Qwen3-VL 4B & same goal, expert & $0.00$ & $0.00$ & $1.00$ & $0.00$ & $0.27$ & $0.07$ & $0.18$ & $0.18$ & $0.18$ \\
 & same goal, noisy & $-0.01$ & $-0.17$ & $0.02$ & $0.21$ & $0.10$ & $0.21$ & $0.18$ & $0.12$ & $0.08$ \\
 & other goals, expert & $0.02$ & $0.21$ & $0.74$ & $0.11$ & $0.26$ & $0.13$ & $0.17$ & $0.16$ & $0.17$ \\
 & other goals, 20\% noisy & $0.11$ & $0.21$ & $0.03$ & $0.20$ & $0.10$ & $0.18$ & $0.16$ & $0.08$ & $0.03$ \\
 & other goals, noisy & $0.13$ & $0.19$ & $0.03$ & $0.16$ & $0.09$ & $0.14$ & $0.17$ & $0.07$ & $0.03$ \\
\midrule
Qwen3-VL 8B & same goal, expert & $0.00$ & $0.00$ & $1.00$ & $0.00$ & $0.28$ & $0.07$ & $0.18$ & $0.19$ & $0.18$ \\
 & same goal, noisy & $-0.08$ & $-0.07$ & $0.02$ & $0.19$ & $0.13$ & $0.21$ & $0.16$ & $0.12$ & $0.07$ \\
 & other goals, expert & $0.01$ & $0.20$ & $0.60$ & $0.14$ & $0.25$ & $0.15$ & $0.18$ & $0.17$ & $0.15$ \\
 & other goals, 20\% noisy & $0.16$ & $0.20$ & $0.03$ & $0.13$ & $0.09$ & $0.12$ & $0.15$ & $0.04$ & $0.02$ \\
 & other goals, noisy & $0.14$ & $0.14$ & $0.04$ & $0.14$ & $0.09$ & $0.12$ & $0.18$ & $0.07$ & $0.03$ \\
\midrule
Xiaomi-Robotics-0 4B & same goal, expert & $0.00$ & $0.00$ & $1.00$ & $0.00$ & $0.26$ & $0.07$ & $0.17$ & $0.17$ & $0.17$ \\
 & same goal, noisy & $-0.06$ & $-0.10$ & $0.01$ & $0.22$ & $0.11$ & $0.21$ & $0.16$ & $0.12$ & $0.06$ \\
 & other goals, expert & $0.01$ & $0.20$ & $0.74$ & $0.09$ & $0.27$ & $0.15$ & $0.16$ & $0.16$ & $0.15$ \\
 & other goals, 20\% noisy & $0.10$ & $0.16$ & $0.10$ & $0.21$ & $0.17$ & $0.18$ & $0.13$ & $0.09$ & $0.07$ \\
 & other goals, noisy & $0.09$ & $0.16$ & $0.08$ & $0.19$ & $0.14$ & $0.17$ & $0.16$ & $0.10$ & $0.06$ \\
\midrule
from scratch & same goal, expert & $0.00$ & $0.00$ & $0.99$ & $0.00$ & $0.27$ & $0.07$ & $0.10$ & $0.10$ & $0.10$ \\
 & same goal, noisy & $-0.29$ & $-0.06$ & $0.41$ & $0.10$ & $0.20$ & $0.13$ & $0.16$ & $0.12$ & $0.09$ \\
 & other goals, expert & $-0.04$ & $0.11$ & $0.44$ & $0.11$ & $0.22$ & $0.15$ & $0.11$ & $0.11$ & $0.10$ \\
 & other goals, 20\% noisy & $-0.33$ & $0.03$ & $0.39$ & $0.09$ & $0.19$ & $0.14$ & $0.16$ & $0.12$ & $0.11$ \\
 & other goals, noisy & $-0.28$ & $0.02$ & $0.36$ & $0.09$ & $0.22$ & $0.15$ & $0.10$ & $0.10$ & $0.10$ \\
\midrule
reference & copying & $0.00$ & $0.00$ & $1.00$ & $0.00$ & $0.27$ & $0.06$ & $0.19$ & $0.19$ & $0.19$ \\
 & goal-based & $0.00$ & $1.00$ & $0.99$ & $0.99$ & $0.29$ & $0.07$ & $0.19$ & $0.18$ & $0.18$ \\
 & outcome-based & $1.01$ & $0.00$ & $1.00$ & $1.00$ & $0.95$ & $0.99$ & $0.19$ & $0.98$ & $1.00$ \\
\bottomrule
\end{tabular}
\end{table}

\begin{table}[h!]
\caption{\textbf{Share of noisy contexts and strength of the goal marker}, for Qwen3-VL 2B trained on demonstrations of other goals. Columns as in \cref{tab:strike}.}
\label{tab:strike_sweep}
\centering
\small
\setlength{\tabcolsep}{4pt}
\begin{tabular}{@{}lccccccccc@{}}
\toprule
 & \multicolumn{2}{c}{reliance on} & \multicolumn{4}{c}{success} & \multicolumn{3}{c}{own attempts} \\
\cmidrule(lr){2-3}\cmidrule(lr){4-7}\cmidrule(l){8-10}
training contexts & outcomes & goals & same & new & noisy & changed & first & second & fourth \\
\midrule
goals hidden & $0.94$ & $0.00$ & $1.00$ & $1.00$ & $0.97$ & $0.94$ & $0.33$ & $0.95$ & $0.97$ \\
marker strength 5\% & $0.82$ & $0.13$ & $1.00$ & $1.00$ & $0.92$ & $0.76$ & $0.32$ & $0.84$ & $0.92$ \\
marker strength 9\% & $0.14$ & $0.78$ & $1.00$ & $1.00$ & $0.44$ & $0.10$ & $0.32$ & $0.37$ & $0.41$ \\
marker strength 18\% & $0.08$ & $0.85$ & $1.00$ & $1.00$ & $0.40$ & $0.07$ & $0.32$ & $0.35$ & $0.38$ \\
marker strength 46\% & $0.07$ & $0.87$ & $1.00$ & $1.00$ & $0.39$ & $0.06$ & $0.32$ & $0.34$ & $0.36$ \\
1\% noisy & $0.74$ & $0.22$ & $1.00$ & $1.00$ & $0.96$ & $0.58$ & $0.32$ & $0.82$ & $0.95$ \\
5\% noisy & $0.96$ & $0.02$ & $1.00$ & $1.00$ & $0.98$ & $0.78$ & $0.32$ & $0.94$ & $0.99$ \\
50\% noisy & $0.98$ & $0.01$ & $1.00$ & $1.00$ & $0.99$ & $0.86$ & $0.32$ & $0.98$ & $1.00$ \\
\bottomrule
\end{tabular}
\end{table}

\begin{table}[h!]
\caption{\textbf{Reliance by task} for Qwen3-VL 4B, on outcomes (o) and on goals (g), by training contexts.}
\label{tab:strike_tasks_rel}
\centering
\small
\setlength{\tabcolsep}{4.5pt}
\begin{tabular}{@{}lcccccccccc@{}}
\toprule
 & \multicolumn{2}{c}{same, expert} & \multicolumn{2}{c}{same, noisy} & \multicolumn{2}{c}{other, expert} & \multicolumn{2}{c}{other, 20\% noisy} & \multicolumn{2}{c}{other, noisy} \\
\cmidrule(lr){2-3}\cmidrule(lr){4-5}\cmidrule(lr){6-7}\cmidrule(lr){8-9}\cmidrule(l){10-11}
task & o & g & o & g & o & g & o & g & o & g \\
\midrule
puck & $0.00$ & $0.00$ & $1.00$ & $-0.98$ & $0.11$ & $0.87$ & $0.99$ & $0.00$ & $0.99$ & $0.00$ \\
ball & $0.00$ & $0.00$ & $0.99$ & $-0.97$ & $0.11$ & $0.86$ & $0.99$ & $0.02$ & $0.99$ & $0.01$ \\
drawer & $0.00$ & $0.00$ & $1.00$ & $-0.97$ & $0.13$ & $0.82$ & $0.98$ & $0.01$ & $0.99$ & $0.00$ \\
cart & $0.00$ & $0.00$ & $0.99$ & $-0.98$ & $0.12$ & $0.81$ & $0.97$ & $-0.01$ & $0.98$ & $0.00$ \\
wagon & $0.00$ & $0.00$ & $0.99$ & $-0.98$ & $0.12$ & $0.81$ & $0.97$ & $-0.01$ & $0.98$ & $0.00$ \\
door & $0.00$ & $0.00$ & $0.98$ & $-0.95$ & $0.07$ & $0.84$ & $0.95$ & $0.03$ & $0.97$ & $0.01$ \\
ramp & $0.00$ & $0.00$ & $1.00$ & $-0.96$ & $0.13$ & $0.84$ & $0.96$ & $0.02$ & $0.98$ & $0.01$ \\
billiard & $0.00$ & $0.00$ & $0.99$ & $-0.97$ & $0.11$ & $0.82$ & $0.95$ & $0.02$ & $0.97$ & $0.00$ \\
turntable & $0.00$ & $0.00$ & $0.33$ & $-0.30$ & $0.04$ & $0.28$ & $0.36$ & $0.23$ & $0.43$ & $0.21$ \\
cushion & $0.00$ & $0.00$ & $-0.46$ & $0.21$ & $-0.01$ & $0.02$ & $-0.22$ & $0.17$ & $-0.29$ & $0.12$ \\
\bottomrule
\end{tabular}
\end{table}

\paragraph{Corrections after the first failure.}
We measure the distances $D_g$ and $D_y$ of \cref{eq:correction} along the path of the object, for the cushion to the cushion and back, and for a hinge at the radius where the arm strikes. We estimate the exponent $p$ as the slope through the origin of $\log(u'/u)$ on $\log(D_g/D_y)$ over the episodes whose first attempt failed and, as for the reliance, over those in which the expert changes the log speed by at most 0.25. For the expert, we use the failed first attempts of the outcome-based reference policy. \Cref{tab:correction} lists the exponents. The exponents of all policies that rely on outcomes agree with those of the expert on the eight training tasks, regardless of their training contexts. Policies that copy or rely on goals hardly change their speed. After reasoning, language models use an exponent of about one half for every training task except the door.

On the held-out tasks, the pretrained policies trained with 20\% noisy contexts increase the speed after 85\% of the failures on the turntable and after every failure on the cushion, although 83\% of the failed attempts were too fast. The policies thus act as if the object had stopped short of the goal. On the cushion, the increase is larger if the puck returned farther toward the robot. In the training tasks, an object that comes to rest farther along the strike direction was always struck harder, and the cushion reverses this relation.

\begin{table}[h!]
\caption{\textbf{Exponent of the correction after the first failed attempt}, by task. The exponents of the policies and of the expert are computed within the range of the noise in training, those of the language models over all errors, as the median over the 20 models.}
\label{tab:correction}
\centering
\small
\setlength{\tabcolsep}{3.4pt}
\begin{tabular}{@{}llcccccccccc@{}}
\toprule
 & & \multicolumn{8}{c}{training tasks} & \multicolumn{2}{c}{held-out tasks} \\
\cmidrule(lr){3-10}\cmidrule(l){11-12}
learner & training contexts & puck & ball & drawer & cart & wagon & door & ramp & billiard & turntable & cushion \\
\midrule
expert &  & $0.60$ & $0.61$ & $0.59$ & $0.92$ & $0.91$ & $1.00$ & $0.68$ & $0.25$ & $0.76$ & $0.95$ \\
\midrule
Qwen3-VL 2B & other goals, 20\% noisy & $0.59$ & $0.60$ & $0.58$ & $0.91$ & $0.90$ & $0.96$ & $0.70$ & $0.25$ & $-0.34$ & $-0.64$ \\
Qwen3-VL 4B & other goals, 20\% noisy & $0.60$ & $0.60$ & $0.58$ & $0.91$ & $0.90$ & $0.98$ & $0.69$ & $0.25$ & $-0.47$ & $-0.97$ \\
Qwen3-VL 8B & other goals, 20\% noisy & $0.59$ & $0.60$ & $0.58$ & $0.91$ & $0.90$ & $0.97$ & $0.68$ & $0.25$ & $-0.58$ & $-1.00$ \\
Xiaomi-Robotics-0 4B & other goals, 20\% noisy & $0.59$ & $0.60$ & $0.58$ & $0.91$ & $0.91$ & $0.96$ & $0.69$ & $0.25$ & $-0.37$ & $-0.75$ \\
from scratch & other goals, 20\% noisy & $0.59$ & $0.60$ & $0.58$ & $0.91$ & $0.90$ & $0.97$ & $0.69$ & $0.25$ & $0.03$ & $-1.04$ \\
\midrule
pretrained models & same goal, expert & $0.00$ & $0.00$ & $0.00$ & $0.00$ & $0.00$ & $0.00$ & $0.00$ & $0.00$ & $0.00$ & $-0.01$ \\
 & same goal, noisy & $0.59$ & $0.60$ & $0.58$ & $0.92$ & $0.91$ & $0.99$ & $0.69$ & $0.25$ & $-0.51$ & $-0.60$ \\
 & other goals, expert & $0.07$ & $0.07$ & $0.07$ & $0.10$ & $0.11$ & $0.07$ & $0.10$ & $0.02$ & $-0.09$ & $-0.06$ \\
 & other goals, noisy & $0.59$ & $0.61$ & $0.59$ & $0.92$ & $0.91$ & $0.99$ & $0.68$ & $0.25$ & $-0.44$ & $-1.01$ \\
\midrule
language models & immediate answer & $0.56$ & $0.55$ & $0.45$ & $0.64$ & $0.60$ & $0.46$ & $0.53$ & $0.24$ & $0.27$ & $0.23$ \\
 & after reasoning & $0.50$ & $0.50$ & $0.52$ & $0.53$ & $0.56$ & $0.90$ & $0.50$ & $0.50$ & $0.85$ & $0.27$ \\
\bottomrule
\end{tabular}
\end{table}

\begin{figure}[h!]
\centering
\includegraphics[width=\textwidth]{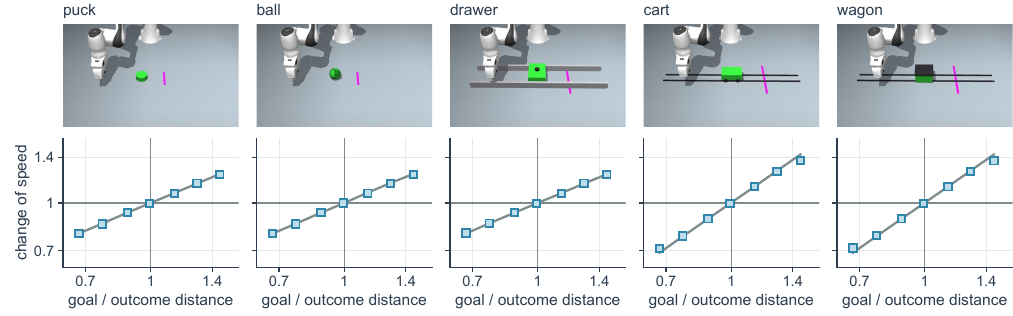}
\caption{\textbf{Matched failures.} Top: outcome images of one failure with identical speed, goal, and outcome for five mechanisms. Bottom: change of the speed after 256 such failures against the ratio of the distance to the goal and the distance covered, for Qwen3-VL 4B trained on demonstrations of other goals with 20\% noisy contexts (markers) and for the expert (lines).}
\label{fig:matched}
\end{figure}

\paragraph{Matched failures.}
In the policies' own attempts, the failures on different mechanisms also differ in speed and error. For the five tasks with the same range of goals (puck, ball, drawer, cart, and wagon), we therefore construct 256 failed executions that are identical in every task. They have the same goal, distance covered, release speed, start point, direction, colors, and light, and we choose the hidden parameter of each task such that this speed leads to this outcome. The distance to the goal is between 0.64 and 1.57 times the distance covered. A policy receives one of these executions and the image of a query with the same goal. \Cref{fig:matched} shows an example and the corrections, and \cref{tab:matched} lists their exponents and the success of the corrected action. All policies that rely on outcomes use the exponent of the expert for each mechanism. A single exponent of 0.7 for all five tasks also reaches the goal in 98\% of these episodes, so the success rate does not show which law a policy applies.

\begin{table}[h!]
\caption{\textbf{Corrections of matched failures}, which have identical speeds, goals, and outcomes for the five mechanisms. Exponent of the correction by task, and success after the correction.}
\label{tab:matched}
\centering
\small
\setlength{\tabcolsep}{4.5pt}
\begin{tabular}{@{}llcccccc@{}}
\toprule
 & & \multicolumn{5}{c}{exponent of the correction} & \\
\cmidrule(lr){3-7}
model & training contexts & puck & ball & drawer & cart & wagon & success \\
\midrule
expert &  & $0.57$ & $0.58$ & $0.57$ & $0.94$ & $0.94$ & $1.00$ \\
controller, $p=0.7$ &  & $0.70$ & $0.70$ & $0.70$ & $0.70$ & $0.70$ & $0.98$ \\
\midrule
Qwen3-VL 2B & other goals, 20\% noisy & $0.57$ & $0.57$ & $0.57$ & $0.94$ & $0.94$ & $1.00$ \\
Qwen3-VL 4B & other goals, 20\% noisy & $0.57$ & $0.58$ & $0.57$ & $0.94$ & $0.94$ & $1.00$ \\
Qwen3-VL 8B & other goals, 20\% noisy & $0.57$ & $0.58$ & $0.57$ & $0.94$ & $0.94$ & $1.00$ \\
Xiaomi-Robotics-0 4B & other goals, 20\% noisy & $0.57$ & $0.57$ & $0.57$ & $0.94$ & $0.94$ & $1.00$ \\
from scratch & other goals, 20\% noisy & $0.57$ & $0.57$ & $0.57$ & $0.94$ & $0.93$ & $1.00$ \\
\midrule
Qwen3-VL 4B & same goal, expert & $0.00$ & $0.00$ & $0.00$ & $0.00$ & $0.00$ & $0.31$ \\
 & same goal, noisy & $0.57$ & $0.58$ & $0.58$ & $0.95$ & $0.94$ & $0.99$ \\
 & other goals, expert & $0.08$ & $0.08$ & $0.09$ & $0.15$ & $0.16$ & $0.36$ \\
 & other goals, noisy & $0.57$ & $0.58$ & $0.57$ & $0.94$ & $0.95$ & $1.00$ \\
\bottomrule
\end{tabular}
\end{table}

\paragraph{One and two failures.}
For each of the ten tasks, 256 further episodes contain two failed executions of the query's goal, both too weak or both too strong by up to 0.25 in the log speed, with deviations that differ by at least 0.08. Under the power law of \cref{eq:correction}, two such executions determine the hidden parameter and the exponent. The policies apply nearly the same correction after the first failure and after both (\cref{tab:unseen}). For the cushion, the exponent depends on the hidden restitution, so the average of the expert is 1.24 in these episodes and 0.95 after own attempts (\cref{tab:correction}).

\paragraph{Changed dynamics.}
In two further sets of 256 such episodes, we change the dynamics of familiar objects. The puck is damped with a time constant from the range of the cart, and the cart is slowed by a friction force from the range of the drawer. The scene, the instruction, and the range of the goals remain those of the puck and of the cart. The policies have encountered every scene and every law of motion in training, but not in this combination. Across all training runs of the five models, the exponent for the damped puck lies between 0.54 and 0.60, and the exponent for the cart with friction lies between 0.85 and 0.92, after one failure as well as after two (\cref{tab:unseen}). These values are close to those for the original dynamics, whereas the expert uses 0.92 and 0.59. We obtain the same result for the policies that receive exact distances, which we describe below, so it is not caused by errors in estimating the outcomes from images. In these tasks, a correction with the wrong exponent still reduces the error. With only the latest attempt as context, the policies therefore solve 94 to 99\% of the tasks at the fourth attempt, compared with 74 to 84\% with all previous attempts as context (\cref{tab:unseen_attempts}).

\paragraph{Policies with exact distances as input.}
To determine why corrections fail on the held-out tasks, we train Qwen3-VL 4B on demonstrations of other goals with 20\% noisy contexts and provide exact distances as input. In the first variant, every image is followed by a token that embeds the logarithm of a distance with a two-layer MLP: $D_g$ after the image of a start and $D_y$ after the image of an outcome. In the second variant, these tokens replace the goal markers and the images of the outcomes, and the images of the starts show only the scene. Everything else is unchanged. On the training tasks, both variants rely on outcomes like the policies that receive only images. If only the distances change, the reliance of the first variant is 0.97. If only the outcome images change, it is 0.00.

\begin{figure}[h!]
\centering
\includegraphics{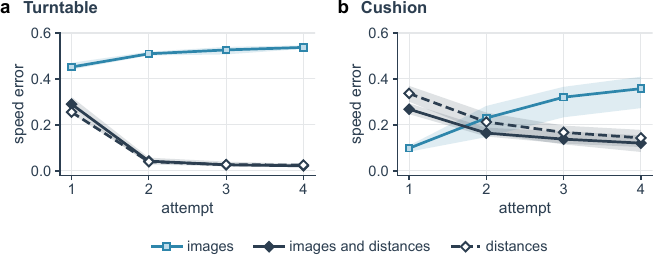}
\caption{\textbf{Repeated attempts on the held-out mechanisms.} Median error of the log release speed at each attempt, for Qwen3-VL 4B that receives images, images and distances, or distances in place of goal markers and outcome images.}
\label{fig:unseen}
\end{figure}

On the held-out tasks, these policies adjust the speed in the correct direction after nearly every failure. Their error decreases with every attempt, whereas the error of the policies that receive only images increases (\cref{fig:unseen}). For the turntable, their exponent is close to that of the expert (\cref{tab:unseen}), and they solve nearly all tasks at the fourth attempt. For the cushion, their exponent is close to that of the puck and less than half of the exponent of the expert. The first attempts on the cushion are 28 to 45\% too fast, and one correction removes less than half of this error. Since the success criterion tolerates an error of only 3\% in the speed, few attempts succeed (\cref{tab:unseen_attempts}). After reasoning, language models, which receive the distances as text, adjust the speed in the correct direction after 87\% of the failures on the turntable and 79\% on the cushion, and their mean success increases from 0.06 at the first attempt to 0.61 at the fourth.

\begin{table}[h!]
\caption{\textbf{Corrections on held-out mechanisms and under changed dynamics}, after one and after two failures. Share of corrections in the correct direction (dir.) and exponent of the corrections ($p$), for the expert and for policies trained on demonstrations of other goals with 20\% noisy contexts, by input and model.}
\label{tab:unseen}
\centering
\small
\setlength{\tabcolsep}{4.5pt}
\begin{tabular}{@{}lllcccccccc@{}}
\toprule
 & & & \multicolumn{4}{c}{held-out mechanism} & \multicolumn{4}{c}{changed dynamics} \\
\cmidrule(lr){4-7}\cmidrule(l){8-11}
 & & & \multicolumn{2}{c}{turntable} & \multicolumn{2}{c}{cushion} & \multicolumn{2}{c}{damped puck} & \multicolumn{2}{c}{cart with friction} \\
\cmidrule(lr){4-5}\cmidrule(lr){6-7}\cmidrule(lr){8-9}\cmidrule(l){10-11}
policy receives & model & failures & dir. & $p$ & dir. & $p$ & dir. & $p$ & dir. & $p$ \\
\midrule
expert &  & one & $1.00$ & $0.75$ & $1.00$ & $1.24$ & $1.00$ & $0.92$ & $1.00$ & $0.59$ \\
 &  & two & $1.00$ & $0.75$ & $1.00$ & $1.23$ & $1.00$ & $0.92$ & $1.00$ & $0.59$ \\
\midrule
images & Qwen3-VL 2B & one & $0.54$ & $0.38$ & $0.49$ & $-0.59$ & $1.00$ & $0.56$ & $1.00$ & $0.85$ \\
 &  & two & $0.53$ & $0.40$ & $0.49$ & $-0.62$ & $1.00$ & $0.56$ & $1.00$ & $0.87$ \\
 & Qwen3-VL 4B & one & $0.52$ & $0.41$ & $0.49$ & $-0.46$ & $1.00$ & $0.56$ & $1.00$ & $0.87$ \\
 &  & two & $0.51$ & $0.43$ & $0.49$ & $-0.46$ & $1.00$ & $0.56$ & $1.00$ & $0.87$ \\
 & Qwen3-VL 8B & one & $0.51$ & $0.41$ & $0.49$ & $-0.40$ & $1.00$ & $0.56$ & $1.00$ & $0.86$ \\
 &  & two & $0.52$ & $0.45$ & $0.49$ & $-0.44$ & $1.00$ & $0.56$ & $1.00$ & $0.88$ \\
 & Xiaomi-Robotics-0 4B & one & $0.56$ & $0.35$ & $0.51$ & $-0.19$ & $1.00$ & $0.56$ & $1.00$ & $0.86$ \\
 &  & two & $0.55$ & $0.39$ & $0.51$ & $-0.26$ & $1.00$ & $0.56$ & $1.00$ & $0.88$ \\
 & from scratch & one & $0.60$ & $0.19$ & $0.13$ & $-0.97$ & $1.00$ & $0.58$ & $1.00$ & $0.90$ \\
 &  & two & $0.61$ & $0.20$ & $0.12$ & $-1.03$ & $0.99$ & $0.57$ & $1.00$ & $0.90$ \\
\midrule
images and distances & Qwen3-VL 4B & one & $1.00$ & $0.79$ & $0.95$ & $0.50$ & $1.00$ & $0.58$ & $1.00$ & $0.93$ \\
 &  & two & $1.00$ & $0.79$ & $0.98$ & $0.49$ & $1.00$ & $0.58$ & $1.00$ & $0.93$ \\
\midrule
distances & Qwen3-VL 4B & one & $0.99$ & $0.88$ & $0.93$ & $0.43$ & $1.00$ & $0.57$ & $1.00$ & $0.93$ \\
 &  & two & $1.00$ & $0.88$ & $0.92$ & $0.43$ & $1.00$ & $0.58$ & $1.00$ & $0.93$ \\
\bottomrule
\end{tabular}
\end{table}

\begin{table}[h!]
\caption{\textbf{Success across repeated attempts by input and context}, for Qwen3-VL 4B. Success at the first, second, and fourth attempt, with all previous attempts or only the latest one as context. The last columns average over the damped puck and the cart with friction.}
\label{tab:unseen_attempts}
\centering
\small
\setlength{\tabcolsep}{4pt}
\begin{tabular}{@{}ll*{12}{c}@{}}
\toprule
 & & \multicolumn{3}{c}{training tasks} & \multicolumn{3}{c}{turntable} & \multicolumn{3}{c}{cushion} & \multicolumn{3}{c}{changed dynamics} \\
\cmidrule(lr){3-5}\cmidrule(lr){6-8}\cmidrule(lr){9-11}\cmidrule(l){12-14}
policy receives & context & 1st & 2nd & 4th & 1st & 2nd & 4th & 1st & 2nd & 4th & 1st & 2nd & 4th \\
\midrule
images & all & $0.32$ & $0.98$ & $1.00$ & $0.13$ & $0.08$ & $0.04$ & $0.20$ & $0.09$ & $0.02$ & $0.13$ & $0.38$ & $0.74$ \\
 & last & $0.32$ & $0.98$ & $1.00$ & $0.12$ & $0.09$ & $0.02$ & $0.20$ & $0.10$ & $0.00$ & $0.13$ & $0.38$ & $0.99$ \\
\midrule
images and distances & all & $0.33$ & $1.00$ & $1.00$ & $0.20$ & $0.84$ & $0.97$ & $0.03$ & $0.05$ & $0.04$ & $0.14$ & $0.37$ & $0.84$ \\
 & last & $0.33$ & $1.00$ & $1.00$ & $0.20$ & $0.84$ & $1.00$ & $0.03$ & $0.04$ & $0.22$ & $0.14$ & $0.37$ & $0.99$ \\
\midrule
distances & all & $0.32$ & $1.00$ & $1.00$ & $0.18$ & $0.88$ & $0.98$ & $0.01$ & $0.04$ & $0.07$ & $0.14$ & $0.35$ & $0.83$ \\
 & last & $0.32$ & $1.00$ & $1.00$ & $0.18$ & $0.88$ & $1.00$ & $0.01$ & $0.04$ & $0.20$ & $0.14$ & $0.35$ & $0.94$ \\
\bottomrule
\end{tabular}
\end{table}

\paragraph{Controllers.}
\Cref{tab:controller} compares policies that rely on outcomes with controllers that require no training. Each controller starts from the first attempts of Qwen3-VL 4B and multiplies the release speed after every attempt by $(D_g/D_y)^p$, where an object that left the scene counts as having covered 1\,m. We test three choices of the exponent $p$. It is either the same for all tasks, where a value of 0.7 solves the most training tasks at the second attempt, or the exponent of the expert for each task, measured on new goals, or an estimate from the last two attempts that starts with 0.5. On the training tasks, the policies need as few attempts as the controller with the exponent of each task. On the held-out tasks, all controllers improve with every attempt, whereas the policies that receive images do not improve.

\begin{table}[h!]
\caption{\textbf{Repeated attempts of policies and controllers.} Success at the first, second, and fourth attempt on the training and the held-out tasks, for the four pretrained models trained on demonstrations of other goals with 20\% noisy contexts and for controllers that multiply the speed by a power $p$ of the ratio of goal to outcome.}
\label{tab:controller}
\centering
\small
\begin{tabular}{@{}lcccccc@{}}
\toprule
 & \multicolumn{3}{c}{training tasks} & \multicolumn{3}{c}{held-out tasks} \\
\cmidrule(lr){2-4}\cmidrule(l){5-7}
 & first & second & fourth & first & second & fourth \\
\midrule
policies that rely on outcomes & $0.32$ & $0.98$ & $1.00$ & $0.15$ & $0.08$ & $0.04$ \\
controller, $p=0.5$ & $0.32$ & $0.76$ & $0.93$ & $0.15$ & $0.28$ & $0.93$ \\
controller, best single exponent, $p=0.7$ & $0.32$ & $0.84$ & $0.88$ & $0.15$ & $0.59$ & $0.99$ \\
controller, $p=1$ & $0.32$ & $0.61$ & $0.76$ & $0.15$ & $0.65$ & $0.90$ \\
controller, $p$ of the task & $0.32$ & $0.97$ & $0.99$ & $0.15$ & $0.69$ & $0.93$ \\
controller, $p$ from the last two attempts & $0.32$ & $0.76$ & $0.98$ & $0.15$ & $0.28$ & $0.99$ \\
\bottomrule
\end{tabular}
\end{table}

\begin{figure}[h!]
\centering
\includegraphics{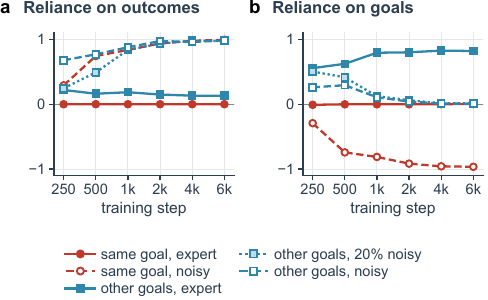}
\caption{\textbf{Reliance during training} of Qwen3-VL 2B, first training run, by training contexts.}
\label{fig:strike_training}
\end{figure}

\paragraph{Reliance during training.}
\Cref{fig:strike_training} shows the reliance of Qwen3-VL 2B at five points of its first training run and at its end. Both reliances stabilize after about 2000 of the 6000 steps. Policies trained on expert demonstrations of other goals rely mainly on goals from the start. Policies trained with 20\% noisy contexts also rely more on goals than on outcomes at first, but rely mainly on outcomes by step 1000. Policies trained on noisy demonstrations of the same goal acquire the correction and the opposite response to moved goals at the same time.

\clearpage
\section{Language Models}
\label{app:llm}

\paragraph{Models.}
We evaluate models with open weights from five families, Qwen3.5~\citep{qwen2026qwen35} and Qwen3.8~\citep{qwen2026qwen38}, Gemma 4~\citep{gemma2026gemma4}, Olmo 3~\citep{olmo2025olmo3}, Ministral 3~\citep{liu2026ministral}, and gpt-oss~\citep{openai2025gptoss}, with vLLM~\citep{kwon2023efficient}. Olmo 3 and Ministral 3 provide separate models for answers with and without reasoning. The other models support both modes, except for gpt-oss, which always reasons. To obtain an immediate answer from gpt-oss, we let it start with the final message. For Qwen3.5 with 35 and 122 billion parameters, we use the FP8 weights.

\paragraph{Prompts.}
The prompt describes the task in one sentence, states that the physical properties are unknown but the same in all attempts, and gives the range of speeds. It then lists the demonstrations and the target of the query:
\begin{quote}\small
A robot has to make an object stop at a target position. The robot strikes a puck, which slides on a table and comes to rest. Positions are distances from the start. The position at which the object stops depends on the speed of the robot and on physical properties that are unknown but the same in all attempts. The robot can reach speeds from 0.06 to 1.35 m/s.\\[3pt]
Attempt 1: the target was 28.3 cm, the speed was 0.602 m/s, and the object stopped at 23.5 cm.\\
Attempt 2: the target was 28.3 cm, the speed was 0.602 m/s, and the object stopped at 23.6 cm.\\
Attempt 3: the target was 28.3 cm, the speed was 0.606 m/s, and the object stopped at 23.6 cm.\\
Attempt 4: the target was 28.3 cm, the speed was 0.602 m/s, and the object stopped at 23.5 cm.\\[3pt]
In attempt 5 the target is 28.3 cm. Which speed should the robot use?\\
Reply with the speed in m/s as a number with three decimals and nothing else.
\end{quote}
This example is a context with changed outcomes. A second format lists the attempts in a table, and a third states the speed and the result before the target. Immediate answers are constrained to a number with three decimals and generated without sampling, and we average the results over the three formats. For answers after reasoning, the last sentence asks the model to reason and to finish with a line that contains the speed. In this case we use the first format, sample with the settings recommended by the authors of each model, and limit the reasoning to 8192 tokens. If the reasoning reaches this limit, we end it and let the model complete the line with the speed. We count an answer without a speed as a failure and exclude it from the reliance.

\paragraph{Tests.}
The episodes, the interventions, and the simulation are those of \cref{app:strike}. We compute the reliance from all episodes, because these models were not trained with a particular range of noise. We test immediate answers on 64 episodes of each of the ten tasks and answers after reasoning on 16 episodes. New goals lie at 0.5 and 2 times the demonstrated distance. In the test with the model's own attempts, the first prompt states that no attempts have been made, and later prompts list all previous attempts. If an object leaves the table, the prompt says so.

\paragraph{Results.}
\Cref{tab:llm} lists all models. For some models, the strategy depends on the format of the prompt. Qwen3.5 with 35 billion parameters copies if each attempt is written as a sentence, relies on goals if the attempts are listed in a table, and relies on outcomes if the sentence states the result before the target. Qwen3.5 with 122 billion parameters copies with the first format and relies on outcomes with the other two. Qwen3.5 with nine billion parameters repeats its failed speed in 99\% of the tasks when it answers immediately, whereas it solves 93\% of the tasks at the fourth attempt after reasoning. At least 96\% of the immediate answers and 98\% of the answers after reasoning contain a valid speed. The share of answers that reach the limit of 8192 tokens varies between 0 and 99\% across models. The gpt-oss models and the two smallest Gemma models, which finish their reasoning well within the limit, rely on outcomes as much as the other models.

\paragraph{Relation between speed and distance.}
From the answers on new goals, we estimate which relation between speed and distance a model assumes. \Cref{tab:llm_exponent} lists the exponent $p$ of the power law $u\propto d^{\,p}$ that best describes the change from the demonstrated to the chosen speed. The exponent of the expert depends on the mechanism. It is about 0.6 if constant friction stops the object, larger on the ramp, and close to one if the motion is damped. Robot policies trained on demonstrations of other goals reproduce these values, whereas language models use nearly the same exponent for all mechanisms. With immediate answers, the exponent lies between 0.8 and 1.1 for Gemma 4 with 12 and 26 billion parameters, the Ministral models, and Olmo 3.1, and between 0.5 and 0.7 for the Qwen models with at least nine billion parameters. After reasoning, it lies between 0.3 and 0.9 for every model that does not copy, and it is only slightly larger for damped motion, mainly because of the door. The corrections of the models' own attempts have similar exponents (\cref{tab:correction}). As a consequence, the models miss many new goals even if they rely on the demonstrated outcomes.

\begin{table}[h!]
\caption{\textbf{Language models as policies}, with immediate answers (left) and after reasoning (right), on the eight training tasks of the robot policies. Reliance on outcomes (o) and on goals (g), success with expert demonstrations of the same goal, on new goals, and after changed outcomes, and success at the second and fourth attempt with the previous attempts as context.}
\label{tab:llm}
\centering
\small
\setlength{\tabcolsep}{3pt}
\begin{tabular}{@{}lcccccccccccccc@{}}
\toprule
 & \multicolumn{7}{c}{immediate answer} & \multicolumn{7}{c}{after reasoning} \\
\cmidrule(lr){2-8}\cmidrule(l){9-15}
 & \multicolumn{2}{c}{reliance} & \multicolumn{3}{c}{success} & \multicolumn{2}{c}{attempt} & \multicolumn{2}{c}{reliance} & \multicolumn{3}{c}{success} & \multicolumn{2}{c}{attempt} \\
\cmidrule(lr){2-3}\cmidrule(lr){4-6}\cmidrule(lr){7-8}\cmidrule(lr){9-10}\cmidrule(lr){11-13}\cmidrule(l){14-15}
model & o & g & same & new & chgd. & 2nd & 4th & o & g & same & new & chgd. & 2nd & 4th \\
\midrule
Gemma-4-E2B & $0.36$ & $-0.28$ & $0.44$ & $0.06$ & $0.01$ & $0.07$ & $0.03$ & $1.02$ & $-0.03$ & $0.98$ & $0.28$ & $0.43$ & $0.23$ & $0.70$ \\
Gemma-4-E4B & $0.30$ & $0.33$ & $0.81$ & $0.09$ & $0.02$ & $0.03$ & $0.02$ & $1.95$ & $-0.16$ & $0.86$ & $0.23$ & $0.17$ & $0.42$ & $0.89$ \\
Gemma-4-12B & $1.26$ & $0.12$ & $0.99$ & $0.30$ & $0.29$ & $0.36$ & $0.64$ & $0.94$ & $0.02$ & $1.00$ & $0.36$ & $0.56$ & $0.40$ & $0.95$ \\
Gemma-4-26B-A4B & $1.36$ & $0.09$ & $1.00$ & $0.37$ & $0.54$ & $0.41$ & $0.76$ & $0.80$ & $-0.03$ & $1.00$ & $0.39$ & $0.62$ & $0.42$ & $0.98$ \\
Gemma-4-31B & $1.29$ & $0.06$ & $1.00$ & $0.33$ & $0.56$ & $0.37$ & $0.89$ & $0.77$ & $0.00$ & $1.00$ & $0.30$ & $0.62$ & $0.52$ & $0.97$ \\
Ministral-3-3B & $0.77$ & $0.69$ & $0.97$ & $0.23$ & $0.23$ & $0.12$ & $0.12$ & $0.70$ & $-0.25$ & $0.97$ & $0.16$ & $0.37$ & $0.30$ & $0.79$ \\
Ministral-3-8B & $0.85$ & $1.29$ & $0.99$ & $0.36$ & $0.14$ & $0.28$ & $0.41$ & $1.06$ & $-0.10$ & $0.96$ & $0.25$ & $0.49$ & $0.33$ & $0.86$ \\
Ministral-3-14B & $1.21$ & $0.60$ & $1.00$ & $0.36$ & $0.28$ & $0.33$ & $0.49$ & $1.00$ & $-0.05$ & $0.97$ & $0.25$ & $0.59$ & $0.33$ & $0.97$ \\
Olmo-3-7B & $-0.02$ & $0.17$ & $0.64$ & $0.12$ & $0.06$ & $0.00$ & $0.00$ & $0.82$ & $-0.06$ & $0.98$ & $0.30$ & $0.55$ & $0.38$ & $0.87$ \\
Olmo-3.1-32B & $0.25$ & $0.36$ & $1.00$ & $0.25$ & $0.10$ & $0.19$ & $0.20$ & $0.77$ & $0.00$ & $1.00$ & $0.24$ & $0.52$ & $0.24$ & $0.95$ \\
Qwen3.5-0.8B & $0.10$ & $0.09$ & $0.93$ & $0.00$ & $0.02$ & $0.00$ & $0.00$ & $0.04$ & $0.01$ & $1.00$ & $0.02$ & $0.02$ & $0.02$ & $0.02$ \\
Qwen3.5-2B & $0.00$ & $0.00$ & $1.00$ & $0.00$ & $0.02$ & $0.00$ & $0.01$ & $0.53$ & $0.00$ & $1.00$ & $0.18$ & $0.27$ & $0.18$ & $0.27$ \\
Qwen3.5-4B & $0.30$ & $0.00$ & $0.98$ & $0.17$ & $0.04$ & $0.14$ & $0.13$ & $0.89$ & $-0.09$ & $0.98$ & $0.36$ & $0.61$ & $0.40$ & $0.93$ \\
Qwen3.5-9B & $0.41$ & $0.36$ & $1.00$ & $0.24$ & $0.04$ & $0.04$ & $0.04$ & $0.81$ & $0.00$ & $1.00$ & $0.31$ & $0.60$ & $0.29$ & $0.93$ \\
Qwen3.5-27B & $1.25$ & $-0.01$ & $1.00$ & $0.30$ & $0.59$ & $0.40$ & $0.74$ & $0.92$ & $0.00$ & $1.00$ & $0.36$ & $0.68$ & $0.38$ & $0.99$ \\
Qwen3.8-27B & $0.99$ & $-0.02$ & $1.00$ & $0.29$ & $0.58$ & $0.41$ & $0.81$ & $0.73$ & $0.00$ & $1.00$ & $0.28$ & $0.61$ & $0.40$ & $0.98$ \\
Qwen3.5-35B-A3B & $0.30$ & $0.23$ & $1.00$ & $0.31$ & $0.22$ & $0.16$ & $0.32$ & $0.73$ & $0.00$ & $1.00$ & $0.28$ & $0.61$ & $0.34$ & $0.95$ \\
Qwen3.5-122B-A10B & $0.60$ & $0.02$ & $1.00$ & $0.27$ & $0.27$ & $0.22$ & $0.50$ & $0.78$ & $0.00$ & $1.00$ & $0.30$ & $0.63$ & $0.34$ & $0.95$ \\
gpt-oss-20b & $0.08$ & $0.02$ & $1.00$ & $0.10$ & $0.03$ & $0.13$ & $0.14$ & $0.88$ & $0.00$ & $1.00$ & $0.29$ & $0.55$ & $0.36$ & $0.98$ \\
gpt-oss-120b & $0.10$ & $-0.01$ & $1.00$ & $0.17$ & $0.07$ & $0.30$ & $0.55$ & $1.02$ & $-0.06$ & $1.00$ & $0.34$ & $0.52$ & $0.30$ & $0.95$ \\
\bottomrule
\end{tabular}
\end{table}

\begin{table}[h!]
\caption{\textbf{Exponent of the relation between speed and distance} in the answers on new goals, for tasks in which constant friction stops the object (puck, ball, drawer), for the ramp, and for tasks with damped motion (cart, wagon, door), with immediate answers and after reasoning. The robot policies are those of Qwen3-VL 4B trained on demonstrations of other goals with 20\% noisy contexts.}
\label{tab:llm_exponent}
\centering
\small
\begin{tabular}{@{}lcccccc@{}}
\toprule
 & \multicolumn{2}{c}{friction} & \multicolumn{2}{c}{ramp} & \multicolumn{2}{c}{damping} \\
\cmidrule(lr){2-3}\cmidrule(lr){4-5}\cmidrule(l){6-7}
 & immediate & reasoning & immediate & reasoning & immediate & reasoning \\
\midrule
expert & \multicolumn{2}{c}{$0.60$} & \multicolumn{2}{c}{$0.74$} & \multicolumn{2}{c}{$0.95$} \\
robot policies & \multicolumn{2}{c}{$0.60$} & \multicolumn{2}{c}{$0.74$} & \multicolumn{2}{c}{$0.95$} \\
\midrule
Gemma-4-E2B & $0.29$ & $0.68$ & $0.34$ & $0.85$ & $0.51$ & $0.79$ \\
Gemma-4-E4B & $0.48$ & $0.76$ & $0.39$ & $0.92$ & $0.63$ & $0.61$ \\
Gemma-4-12B & $1.07$ & $0.67$ & $1.07$ & $0.63$ & $1.05$ & $0.79$ \\
Gemma-4-26B-A4B & $1.00$ & $0.54$ & $0.99$ & $0.48$ & $1.00$ & $0.76$ \\
Gemma-4-31B & $0.75$ & $0.57$ & $0.58$ & $0.51$ & $0.79$ & $0.70$ \\
Ministral-3-3B & $0.80$ & $0.40$ & $0.94$ & $0.43$ & $0.84$ & $0.49$ \\
Ministral-3-8B & $0.97$ & $0.55$ & $1.00$ & $0.59$ & $1.01$ & $0.47$ \\
Ministral-3-14B & $0.99$ & $0.72$ & $0.98$ & $0.53$ & $1.04$ & $0.62$ \\
Olmo-3-7B & $0.36$ & $0.49$ & $0.37$ & $0.44$ & $0.53$ & $0.67$ \\
Olmo-3.1-32B & $0.92$ & $0.72$ & $1.08$ & $0.71$ & $0.85$ & $0.71$ \\
Qwen3.5-0.8B & $0.03$ & $0.05$ & $0.00$ & $-0.03$ & $0.29$ & $0.14$ \\
Qwen3.5-2B & $0.01$ & $0.41$ & $0.00$ & $0.33$ & $0.00$ & $0.35$ \\
Qwen3.5-4B & $0.32$ & $0.57$ & $0.46$ & $0.47$ & $0.47$ & $0.73$ \\
Qwen3.5-9B & $0.62$ & $0.51$ & $0.67$ & $0.51$ & $0.56$ & $0.64$ \\
Qwen3.5-27B & $0.56$ & $0.64$ & $0.50$ & $0.51$ & $0.63$ & $0.79$ \\
Qwen3.8-27B & $0.50$ & $0.51$ & $0.51$ & $0.50$ & $0.58$ & $0.60$ \\
Qwen3.5-35B-A3B & $0.59$ & $0.53$ & $0.51$ & $0.50$ & $0.64$ & $0.60$ \\
Qwen3.5-122B-A10B & $0.69$ & $0.55$ & $0.52$ & $0.45$ & $0.65$ & $0.65$ \\
gpt-oss-20b & $0.41$ & $0.71$ & $0.53$ & $0.66$ & $0.35$ & $0.66$ \\
gpt-oss-120b & $0.34$ & $0.81$ & $0.42$ & $0.77$ & $0.46$ & $0.84$ \\
\bottomrule
\end{tabular}
\end{table}

\clearpage
\section{Pushing Task}
\label{app:push}

In the tasks of \cref{sec:vla}, the policy makes a single decision per episode. This appendix extends the analysis to a closed-loop pushing task, in which the policy acts at every step of a motion with contact and observes complete demonstration trajectories as states or as images.

\paragraph{Task and policies.}
A spherical pusher moves a puck toward a goal on a table simulated in MuJoCo~\citep{todorov2012mujoco}. The goal lies beyond the reach of the pusher, so the pusher has to accelerate the puck and release it, and the puck slides the remaining distance. Its stopping point depends on the release speed and on the hidden friction, which varies by a factor of six between episodes. The policy sets the velocity of the pusher every 50\,ms and observes the pusher, the puck, and the goal. An episode succeeds if the puck stops within 5\,cm of the goal. An expert that knows the friction always succeeds, whereas a trained policy without demonstrations succeeds in about 10\% of the episodes. The policy is a transformer whose context contains the observations and actions of up to four demonstrations. The training contexts vary as before, with noise that scales the release speed by a factor between $e^{-0.3}$ and $e^{0.3}$. Because the observations include the goal, every demonstration shows both its goal and its outcome. In one variant, we hide the goals of the demonstrations. Three reference controllers implement copying, goal-based inference, and outcome-based inference, and they respond as predicted in \cref{tab:predictions}.

\begin{figure*}[h!]
\centering
\includegraphics[width=0.98\textwidth]{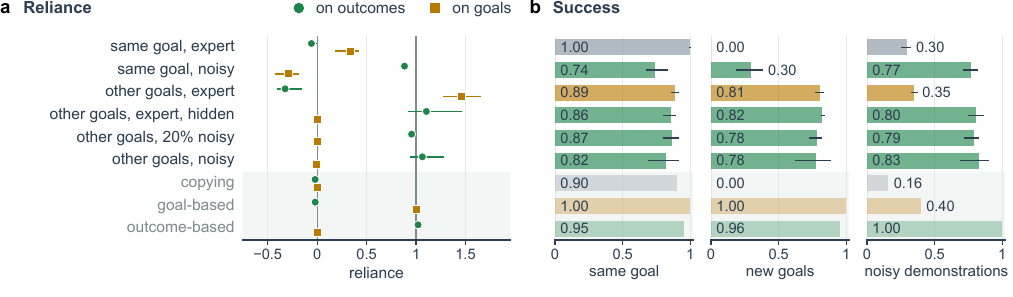}
\caption{\textbf{Pushing policies that rely on goals and policies that rely on outcomes achieve similar success on new goals, but differ with noisy demonstrations.} Rows show training contexts (hidden: the demonstrations do not show their goals) and, below, reference controllers. (a) Reliance of the release speed on outcomes and on goals. (b) Success with expert demonstrations of the same goal, with expert demonstrations of another goal, and with noisy demonstrations of the same goal. The color of a bar indicates the main evidence that the policy uses: the demonstrated action (gray), the goals (amber), or the outcomes (green).}
\label{fig:push}
\end{figure*}

\paragraph{Learned strategies.}
Policies trained on expert demonstrations of the same goal succeed in every episode at the demonstrated distance and in no episode at a new distance, and their release speed responds only weakly to either intervention. They copy the demonstrated action. Policies trained on expert demonstrations of other goals solve most queries with new goals. Moved goals change their release speed more strongly than that of the goal-based reference (reliance 1.45), whereas changed outcomes cause a weaker response in the opposite direction (reliance $-0.32$; \cref{fig:push}a). The two reliances still sum to about one. A likely reason for the strong reliance on goals is that every observation in a demonstration contains the goal, whereas the stopping point is visible only at the end. According to \cref{app:proofs}, repeating a feature in the input has the same effect as increasing its scale. If the goals are hidden, the same training contexts lead to a reliance on outcomes of about one and to similar success on new goals, so the outcomes alone provide sufficient information.

Policies trained on noisy demonstrations of other goals rely on outcomes and ignore the goals, and 20\% noisy contexts have the same effect. Policies trained on noisy demonstrations of the same goal correct each demonstration relative to its recorded goal, like the sliding transformers, and seldom solve new goals. Success on new goals again does not reveal the strategy. Policies trained on expert and on noisy demonstrations of other goals succeed in 81\% and 78\% of the episodes, respectively. With noisy demonstrations at test time, however, policies trained on expert demonstrations succeed in only 35\% of the episodes, compared with 83\% for policies trained on noisy demonstrations (\cref{fig:push}b).

\begin{figure}[h!]
\centering
\includegraphics{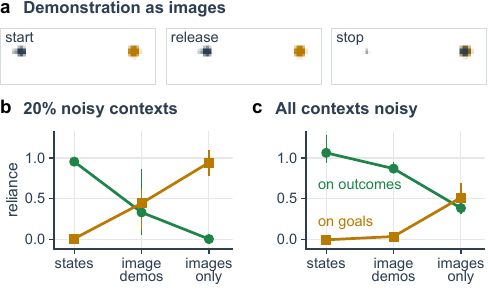}
\caption{\textbf{Policies rely more on goals if outcomes are harder to estimate.} (a) Crops from an image demonstration at the resolution that the policy receives, with the puck (dark), the pusher (gray), and the goal (amber). (b, c) Reliance of pushing policies that observe states, image demonstrations, or images only, trained on demonstrations of other goals with 20\% or 100\% noisy contexts.}
\label{fig:images}
\end{figure}

\paragraph{Demonstrations as images.}
If the reliance depends on the scale of the evidence in the input, it should shift toward goals when outcomes are harder to estimate. An image demonstration shows the goal as a fixed region in every frame, whereas the outcome has to be recovered from the position of a small puck across frames (\cref{fig:images}a). We therefore train policies with demonstrations given as images from an overhead camera. In a further variant, the policy also observes its own episode through images. With the same training contexts, policies that receive images rely more on goals. With 20\% noisy contexts, policies that observe states rely on outcomes, policies with image demonstrations rely on both, and policies that observe only images rely on goals (\cref{fig:images}b). If all contexts are noisy, policies with image demonstrations also rely on outcomes, and policies that observe only images rely on both (\cref{fig:images}c). The images thus contain the necessary information, but policies use it only if a larger share of the training demonstrations is imperfect. Image-based policies release the puck less precisely and succeed less often overall, but the strategies differ as before. With image demonstrations, noise reduces the success of policies trained on expert demonstrations of other goals from 65\% to 20\%, whereas it does not reduce the success of policies trained on noisy demonstrations of other goals.

\begin{figure}[h!]
\centering
\includegraphics[height=2.06in]{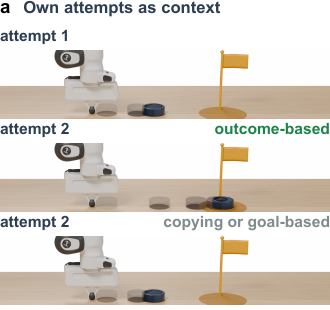}\hfill
\includegraphics[height=2.06in]{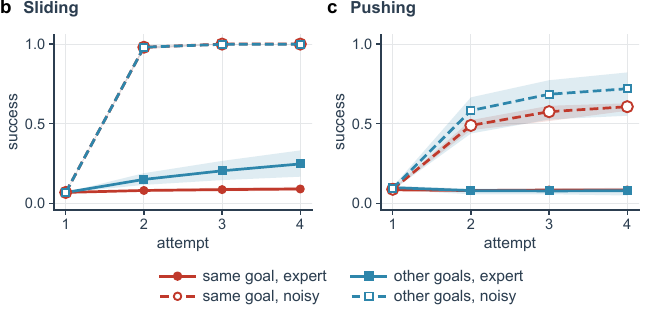}
\caption{\textbf{Own attempts as context.} (a) Predicted behavior. The first attempt is made without demonstrations, and the puck stops short of the goal. With this attempt as context, outcome-based inference leads to a stronger push, whereas copying and goal-based inference repeat the action. (b) Success at each attempt of sliding policies whose demonstrations record their goals, by training contexts. (c) The same for pushing policies.}
\label{fig:retry_small}
\end{figure}

\paragraph{Own attempts.}
Sliding policies trained on noisy demonstrations solve 7\% of the tasks at the first attempt and 98\% at the second (\cref{fig:retry_small}). Pushing policies trained on noisy demonstrations of other goals improve from 10\% at the first attempt to 58\% at the second and 72\% at the fourth. Policies that copy do not improve, and pushing policies that rely on goals do not improve either. At the second attempt, pushing policies that rely on goals solve fewer than 2\% of the tasks that they failed at the first attempt, compared with 56\% for pushing policies that rely on outcomes, although both achieve similar success on new goals. Sliding policies that rely equally on goals and outcomes improve slowly, because the recorded goal of a failed attempt appears to confirm the error.

\paragraph{Simulation.}
The puck is a cylinder of radius 4\,cm, height 3\,cm and mass 0.2\,kg. The pusher is a sphere of radius 1.5\,cm and mass 0.5\,kg whose center lies at the height of the puck's center of mass, so that pushing does not tip the puck. The pusher moves on two slide joints driven by velocity actuators with gain 60 and force limit 60\,N. Only the contacts between puck and table, with the episode's friction, and between puck and pusher, with friction 0.1, are simulated. The physics step is 1\,ms and the policy acts every 50\,ms for 60 steps. In every episode the pusher can travel at most 0.36\,m ahead of its start. Friction is drawn log-uniformly from $[0.05,0.3]$, the puck starts in a region of 10 by 16\,cm, and the goal lies $0.4$ to $1.0$\,m away in a direction within 20 degrees of the reach direction. With a physics step of 2\,ms, a fast puck rose by up to 3\,mm through integration error at high friction. At 1\,ms the stopping distances agree with the law of friction to within 1.3\%, and every simulated episode is checked to keep the puck within 2\,mm of the table.

\paragraph{Expert and demonstrations.}
The expert keeps the pusher behind the puck on the line to the goal, accelerates at 8\,m/s$^2$, and at every step computes the speed $u$ that, held for the next $\Delta t=50$\,ms, would leave the puck sliding to the goal: $D-\frac{v+u}{2}\Delta t=u^2/(2\mu g)$ for remaining distance $D$ and current speed $v$. It commands that speed once it is reachable and stops the pusher at the following step. The expert stops the puck within 2.2\,cm of the goal in 99\% of its episodes. A noisy execution scales $u$ by $e^{a\xi}$ with $\xi\sim\mathcal{U}[-1,1]$ and $a=0.3$ unless stated otherwise, which moves the stopping point by a factor of up to about $e^{\pm0.6}$. The training data consist of 3000 friction values, each with six goal distances and five demonstrations per distance from different start points and directions. Every demonstration is recorded once by the expert and once with noise.

\paragraph{Policy and training.}
A context token is every other step of a demonstration, from the first observation to the last. It embeds the observation and the action with an MLP and adds embeddings of the time step and of a randomly assigned demonstration identifier. A query token embeds the current observation and the time step. Four pre-norm layers of width 128 update the context tokens with attention among themselves and the query tokens with attention to the context tokens and to themselves, so a context is encoded once per episode; the model has 0.86 million parameters. Training predicts all 60 expert actions of a query episode with the squared error, with AdamW at learning rate $3\cdot10^{-4}$, batches of 128 episodes for 20{,}000 steps, and between zero and four demonstrations per batch.

\paragraph{Demonstrations as images.}
Image demonstrations are orthographic top views of 120 by 80 pixels (2.4\,cm per pixel) with one channel each for the puck, the pusher, and the goal region, a disk with the success radius; edges are anti-aliased. A context token embeds the image features of every fourth step of a demonstration together with the pusher's position and velocity and the action. The image encoder has three convolutions with 32 channels, the first with stride two, followed by spatial-softmax keypoints~\citep{levine2016endtoend} and average pooling. If the goals are hidden, the images of the demonstrations do not show them. The query is given as a state, and training runs for 16{,}000 steps with batches of 128 episodes. Policies that observe only images receive their own episode through its current and previous image. They are trained for 12{,}000 steps with batches of 64 episodes and 20 query steps per episode. They release the puck less precisely than the others, and with four demonstrations from their training distribution they succeed in 0.2 to 0.6 of the episodes.

\paragraph{Evaluation and reference controllers.}
Every test uses 512 new episodes rolled out in closed loop, with four demonstrations simulated for the test. The response of a policy is the change of its log release speed, measured as the highest speed of the puck in the episode. For the reliance on outcomes, we regress this change on the change of the expert's log release speed between the two frictions. For the reliance on goals, we regress it on the change of the log release speed of the goal-based reference. Goals are moved by a factor between 0.7 and 1.6, chosen so that they stay between 0.35 and 1.1\,m from the start. New goals are tested at $r\in\{0.5,0.71,1.41,2\}$ times the demonstrated distance. The outcome-based controller estimates friction from each demonstration as $v^2/(2gx)$ at its fastest observed step, where $x$ is the distance that the puck still slides. The goal-based controller inverts the expert's release rule at the last pushing step of each demonstration. Both average the logarithms of their estimates and then act like the expert with that friction. The copying controller releases the puck at the speed of the demonstration whose goal distance is closest to that of the query. Without demonstrations, all three act like an expert that assumes the geometric mean of the friction range.

\paragraph{Results for all observation types.}
\Cref{tab:push} lists all policies for states, image demonstrations, and images only. If the goals of the demonstrations are hidden, policies with image demonstrations rely on outcomes as strongly as policies that observe states. Policies that observe only images do not rely on outcomes after training on contexts with hidden goals or with demonstrations of the same goal.

\begin{table}[h!]
\caption{\textbf{Pushing policies by observation and training contexts, and reference controllers.} Reliance, success with expert demonstrations of the same goal, on new goals, and with noisy demonstrations, and success at the first, second, and fourth attempt with the previous attempts as context.}
\label{tab:push}
\centering
\small
\setlength{\tabcolsep}{4.4pt}
\begin{tabular}{@{}llcccccccc@{}}
\toprule
 & & \multicolumn{2}{c}{reliance on} & \multicolumn{3}{c}{success} & \multicolumn{3}{c}{own attempts} \\
\cmidrule(lr){3-4}\cmidrule(lr){5-7}\cmidrule(l){8-10}
observation & training contexts & outcomes & goals & same goal & new goals & noisy demos & first & second & fourth \\
\midrule
states & same goal, expert & $-0.06$ & $0.33$ & $1.00$ & $0.00$ & $0.30$ & $0.09$ & $0.08$ & $0.09$ \\
 & same goal, noisy & $0.88$ & $-0.29$ & $0.74$ & $0.30$ & $0.77$ & $0.09$ & $0.49$ & $0.61$ \\
 & other goals, expert & $-0.32$ & $1.45$ & $0.89$ & $0.81$ & $0.35$ & $0.10$ & $0.08$ & $0.08$ \\
 & \quad goals hidden & $1.10$ & $0.00$ & $0.86$ & $0.82$ & $0.80$ & $0.09$ & $0.59$ & $0.72$ \\
 & other goals, 20\% noisy & $0.95$ & $0.01$ & $0.87$ & $0.78$ & $0.79$ & $0.10$ & $0.54$ & $0.72$ \\
 & other goals, noisy & $1.06$ & $-0.01$ & $0.82$ & $0.78$ & $0.83$ & $0.10$ & $0.58$ & $0.72$ \\
\midrule
image demonstrations & same goal, expert & $-0.03$ & $0.09$ & $0.99$ & $0.00$ & $0.26$ & $0.08$ & $0.10$ & $0.10$ \\
 & same goal, noisy & $0.73$ & $0.00$ & $0.31$ & $0.25$ & $0.41$ & $0.09$ & $0.20$ & $0.25$ \\
 & other goals, expert & $-0.02$ & $1.62$ & $0.65$ & $0.61$ & $0.20$ & $0.08$ & $0.05$ & $0.04$ \\
 & \quad goals hidden & $1.10$ & $0.00$ & $0.33$ & $0.32$ & $0.36$ & $0.08$ & $0.17$ & $0.25$ \\
 & other goals, 20\% noisy & $0.33$ & $0.44$ & $0.31$ & $0.33$ & $0.33$ & $0.08$ & $0.12$ & $0.12$ \\
 & other goals, noisy & $0.87$ & $0.03$ & $0.35$ & $0.37$ & $0.40$ & $0.09$ & $0.20$ & $0.25$ \\
\midrule
images only & same goal, expert & $-0.06$ & $0.10$ & $0.55$ & $0.03$ & $0.24$ & $0.11$ & $0.10$ & $0.09$ \\
 & same goal, noisy & $0.00$ & $0.00$ & $0.13$ & $0.11$ & $0.27$ & $0.10$ & $0.09$ & $0.09$ \\
 & other goals, expert & $-0.08$ & $1.33$ & $0.28$ & $0.36$ & $0.24$ & $0.10$ & $0.10$ & $0.06$ \\
 & \quad goals hidden & $0.00$ & $0.00$ & $0.16$ & $0.15$ & $0.21$ & $0.10$ & $0.10$ & $0.08$ \\
 & other goals, 20\% noisy & $0.00$ & $0.94$ & $0.19$ & $0.30$ & $0.24$ & $0.11$ & $0.10$ & $0.07$ \\
 & other goals, noisy & $0.38$ & $0.51$ & $0.17$ & $0.24$ & $0.23$ & $0.11$ & $0.13$ & $0.15$ \\
\midrule
reference & copying & $-0.02$ & $0.00$ & $0.90$ & $0.00$ & $0.16$ & $0.10$ & $0.10$ & $0.10$ \\
 & goal-based & $-0.02$ & $1.00$ & $1.00$ & $1.00$ & $0.40$ & $0.10$ & $0.09$ & $0.10$ \\
 & outcome-based & $1.02$ & $0.00$ & $0.95$ & $0.96$ & $1.00$ & $0.10$ & $0.96$ & $0.99$ \\
\bottomrule
\end{tabular}
\end{table}

\begin{figure}[h!]
\centering
\includegraphics{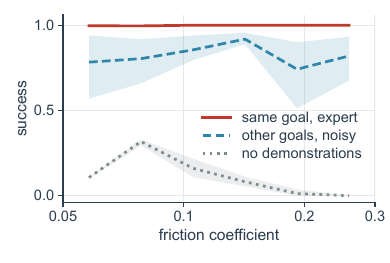}
\caption{\textbf{Success as a function of friction} for pushing policies with four expert demonstrations of the same goal and without demonstrations. The legend gives the training contexts.}
\label{fig:push_value}
\end{figure}

\paragraph{Demonstrations and friction.}
Without demonstrations, the policies succeed only if the friction is close to the value that they assume. With four expert demonstrations of the same goal, policies trained on such demonstrations succeed at every friction, and policies trained on noisy demonstrations of other goals succeed in most episodes (\cref{fig:push_value}).

\paragraph{Further training contexts and larger networks.}
\Cref{tab:push_extra} lists policies that observe states and were trained with less noise, with noise in only a share of the contexts, or with fewer friction values, and policies with eight layers of width 256 (6.5 million parameters instead of 0.86 million). With noise $0.1$ on demonstrations of the same goal, the policy responds more strongly than the expert to changed outcomes and solves almost no new goals. Policies trained on demonstrations of other goals rely on both outcomes and goals with 5\% noisy contexts and on outcomes with 20\%. If their training contains only 16 friction values, their reliance on goals is lower than with 3000 values. The larger networks learn the same strategies as the default ones. Their success over four attempts with their own attempts as context is 0.09, 0.10, 0.10, 0.10 when trained on expert demonstrations of the same goal, 0.10, 0.11, 0.12, 0.11 for expert demonstrations of other goals, and 0.11, 0.77, 0.87, 0.90 for noisy demonstrations of other goals.

\begin{table}[h!]
\caption{\textbf{Additional results for pushing policies that observe states.} Reliance, and success with expert demonstrations of the same goal, on new goals, and with noisy demonstrations.}
\label{tab:push_extra}
\centering
\small
\begin{tabular}{@{}lccccc@{}}
\toprule
 & \multicolumn{2}{c}{reliance on} & \multicolumn{3}{c}{success} \\
\cmidrule(lr){2-3}\cmidrule(l){4-6}
training contexts & outcomes & goals & same goal & new goals & noisy demos \\
\midrule
same goal, noise 0.1 & $2.12$ & $-0.59$ & $0.94$ & $0.04$ & $0.46$ \\
same goal, noise 0.2 & $0.98$ & $-0.47$ & $0.81$ & $0.15$ & $0.65$ \\
same goal, noise 0.3 & $0.88$ & $-0.29$ & $0.74$ & $0.30$ & $0.77$ \\
same goal, 5\% noisy & $1.47$ & $-0.52$ & $0.99$ & $0.00$ & $0.57$ \\
same goal, 20\% noisy & $1.19$ & $-0.54$ & $0.98$ & $0.01$ & $0.69$ \\
other goals, 5\% noisy & $0.57$ & $0.38$ & $0.82$ & $0.75$ & $0.59$ \\
other goals, 20\% noisy & $0.95$ & $0.01$ & $0.87$ & $0.78$ & $0.79$ \\
other goals, expert, 16 frictions & $0.07$ & $0.80$ & $0.80$ & $0.72$ & $0.46$ \\
other goals, expert, 128 frictions & $-0.31$ & $1.35$ & $0.88$ & $0.79$ & $0.36$ \\
other goals, expert, 3000 frictions & $-0.32$ & $1.45$ & $0.89$ & $0.81$ & $0.35$ \\
\midrule
larger network, same goal, expert & $0.00$ & $0.14$ & $1.00$ & $0.00$ & $0.29$ \\
larger network, other goals, expert & $-0.88$ & $2.42$ & $0.95$ & $0.95$ & $0.27$ \\
larger network, other goals, noisy & $0.99$ & $-0.01$ & $0.94$ & $0.94$ & $0.95$ \\
\bottomrule
\end{tabular}
\end{table}

\end{document}